%% file: main.tex
\documentclass[10pt,twocolumn,letterpaper]{article}
\usepackage[pagenumbers]{cvpr}
\makeatletter
\renewcommand\LenToUnit[1]{\strip@pt\dimexpr#1*\p@/\unitlength\relax}
\makeatother

\input{preamble}

\usepackage{microtype}
\usepackage{enumitem}
\usepackage{colortbl}
\usepackage{multirow}
\definecolor{oursrow}{RGB}{232,242,250}
\usepackage{placeins}
\newcommand{\exptag}[1]{\unskip}
\newcommand{\pv}[1]{#1}\newcommand{\hyp}[1]{#1}
\renewcommand{\dbltopfraction}{0.92}
\renewcommand{\topfraction}{0.92}

\usepackage{dblfloatfix}
\usepackage{multicol}
\usepackage{listings}
\definecolor{oursviolet}{HTML}{7E57C2}
\definecolor{commitgreen}{RGB}{30,130,70}
\definecolor{rejectred}{RGB}{190,40,40}
\newsavebox{\promptboxbin}
\newenvironment{promptbox}[1]{\par\noindent\setlength{\fboxrule}{.7pt}\setlength{\fboxsep}{0pt}%
  \begin{lrbox}{\promptboxbin}\begin{minipage}{\dimexpr\linewidth-1.4pt\relax}%
  \colorbox{oursviolet!82!black}{\makebox[\linewidth][l]{\rule[-4pt]{0pt}{15pt}\hspace{7pt}%
  \textcolor{white}{\sffamily\bfseries\small #1}}}\par\vspace{5pt}%
  \hspace*{7pt}\begin{minipage}{\dimexpr\linewidth-14pt\relax}}%
 {\end{minipage}\par\vspace{6pt}\end{minipage}\end{lrbox}%
  \fcolorbox{oursviolet!75!black}{oursviolet!3}{\usebox{\promptboxbin}}\par}
\definecolor{alggray}{RGB}{110,110,110}
\DeclareCaptionType{algo}[Algorithm][List of Algorithms]
\newcommand{\cmt}[1]{\hfill{\color{alggray}\(\triangleright\) #1}}
\definecolor{cvprblue}{rgb}{0.21,0.49,0.74}
\usepackage[pagebackref,breaklinks,colorlinks,allcolors=cvprblue]{hyperref}
\def\confName{CVPR}
\def\confYear{2027}
\newcommand{\method}{\textsc{VerifyCAM}}

\input{result_macros.tex}
\AtBeginDocument{\crefname{algo}{Alg.}{Algs.}}
\title{Executing Before Committing:\\Closed-Loop Agentic CAM for Indexed 3+2-Axis Machining}
\author{Sangmin Hong \qquad Kyoung Mu Lee\\
Seoul National University\\
{\tt\small \{mchiash2, kyoungmu\}@snu.ac.kr}
}

\begin{document}
\twocolumn[{%
\renewcommand\twocolumn[1][]{#1}%
\maketitle
\vspace{-2.2em}
\begin{center}
\includegraphics[width=\linewidth]{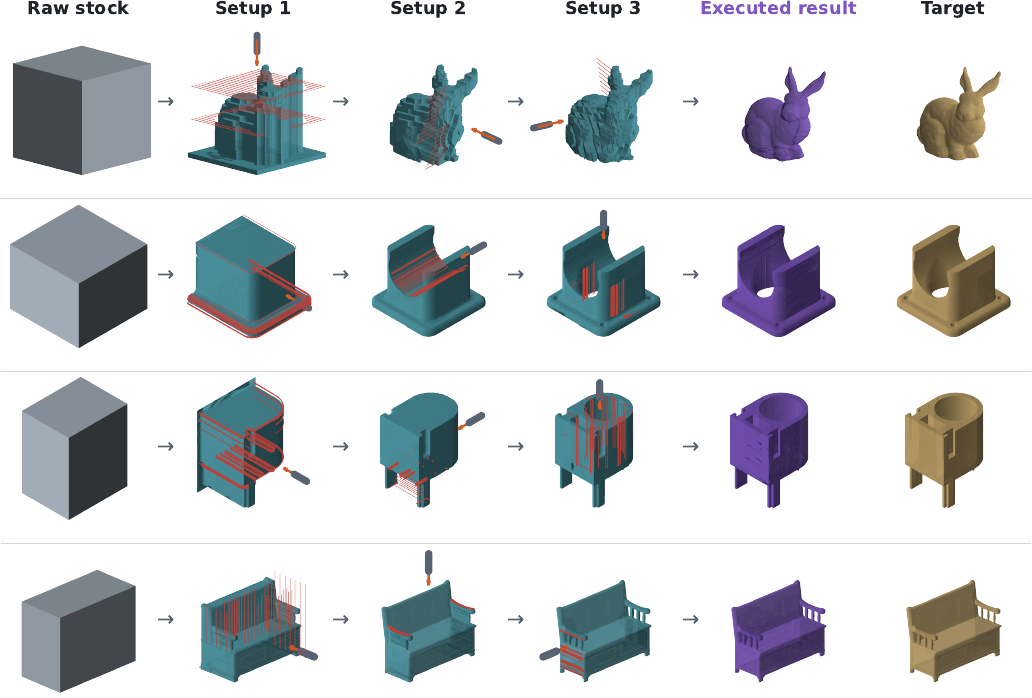}
\vspace{-1.4em}
\captionof{figure}{\textbf{Planning against executed stock.} Each row carves a raw block into the target through
indexed 3+2 setups executed in CIMCO (red: executed feed moves, orange: tool axis). The executed
result (purple) closely reproduces the target (sand).}
\label{fig:teaser}
\end{center}
\vspace{0.4em}
}]
\input{abstract.tex}
\input{introduction.tex}
\input{related_work.tex}
\input{method.tex}
\input{experiments.tex}
\input{conclusion.tex}

{\small
\bibliographystyle{ieeenat_fullname}
\bibliography{references}}

\clearpage
\appendix
\renewcommand{\thefigure}{S\arabic{figure}}
\renewcommand{\thetable}{S\arabic{table}}
\renewcommand{\thealgo}{S\arabic{algo}}
\setcounter{figure}{0}\setcounter{table}{0}
\input{supp_assets/grid_counts.tex}
{\renewcommand{\dbltopfraction}{0.85}\renewcommand{\topfraction}{0.9}

\input{appendix.tex}}
\end{document}

%% file: preamble.tex
\usepackage{cuted} 

\usepackage{currfile} 

\usepackage{caption} 

%% file: abstract.tex
\begin{abstract}
Computer-aided manufacturing (CAM) turns a target shape into a machining process, deciding from which
directions to approach the part, which cutter reaches each surface, and how to sequence the cuts.
Although learning-based CAM has made steady progress on the ABC and ShapeNet benchmarks, it plans
before the consequences of a cut are known, and it is evaluated by how closely the simulated part
matches the target rather than by whether a machine can execute the program. To overcome these
limitations, we propose \method{}, a closed-loop agentic CAM framework that executes every setup
before committing it. At each refinement step, the policy, a coding agent, observes the current stock and its residuals and
proposes the next operation, a deterministic CAM compiler turns it into G-code, and a retention gate
commits it as a setup only if CIMCO simulation finds it feasible and it improves the part. We evaluate \method{} with a machine-simulation audit of both benchmarks, using
models of real tools, holders, fixtures, and a held-out machine. The audit shows that geometric scores
substantially overstate how many programs a machine can actually execute, mostly through holder
contact that no voxel or surface metric sees. Executing before committing raises joint success
for LLM and LLM-free policies, machine checks in the retention gate keep programs valid without
sacrificing accuracy, and with real tools, the agentic loop reproduces targets on both benchmarks
more faithfully than prior learning-based CAM. Extensive experiments justify the necessity of executing
before committing and the effectiveness of \method{} for machinable CAM.
\end{abstract}

%% file: introduction.tex
\section{Introduction}
\label{sec:intro}
CNC machining is the standard way to make functional metal and plastic parts, yet programming a CNC machine remains manual, expert work in computer-aided manufacturing
(CAM) software. A target shape specifies what the machine should produce, not how, so a
planner must choose from which direction to approach the part, which cutter can reach each surface,
and how to sequence roughing and finishing. These choices are coupled through the evolving stock, since a
setup that roughs one side changes which surfaces later cutters can reach, and a holder that clears
the finished part may still hit the stock or the vise midway. Recovering a machining process from
shape is therefore shape-program inference, as in CSGNet~\cite{csgnet}, ShapeAssembly~\cite{shapeassembly}, and Text2CAD~\cite{text2cad}, over a
changing physical state, whose program must also be executable on a real machine.

\begin{figure}[t]
\centering
\includegraphics[width=\linewidth,trim={0 0 46pt 0},clip]{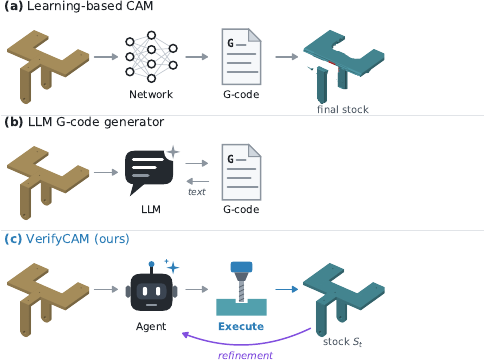}
\vspace{-1.6em}
\caption{\textbf{Comparison of CAM paradigms.} (a) Learning-based CAM and (b) LLM G-code generators check only
finished programs or text, while (c) \method{} executes each operation and refines from the executed
stock $S_t$.}
\label{fig:paradigm}
\vspace{-1.0em}
\end{figure}

With the advent of deep learning, learning-based CAM has begun to predict this process directly from
geometry. CNC-Net~\cite{cncnet} learns milling and drilling primitives through differentiable shape
reconstruction, Geo2Gcode~\cite{shape2gcode} selects orientations, strategies, and parameters with a
learned policy, and DeepMS~\cite{deepms} and CNCGen~\cite{cncgen} predict removal-volume sequences or
stock-conditioned toolpaths (Fig.~\ref{fig:paradigm}a). Even though these methods reproduce target shapes
well, they determine every cut before its consequences are known, so a cut that gouges the part, leaves
material that no later tool can reach, or exhausts the machining budget is discovered only after the whole
program exists, when it can no longer be corrected. 
Moreover, their evaluation never sees the
machine. Replaying final programs in CIMCO on a model of a real A/C 5-axis machine with
models of real tools, holders, fixtures, and axis limits (Tab.~\ref{tab:physical}), many programs from learning-based and
commercial CAM collide or over-travel, and holder contact, the dominant failure, is invisible to every
geometric metric. Meanwhile, LLM agents such as ToolCAD~\cite{toolcad} act on CAD engines, and LLM G-code generators such as
GLLM~\cite{gllm} write G-code (Fig.~\ref{fig:paradigm}b), but they check text or finished programs rather than the
stock, and the LLM itself writes coordinates.

To overcome the challenges mentioned above, we propose \method{}, a closed-loop agentic CAM framework
(Fig.~\ref{fig:paradigm}c) in which the policy must look before it cuts, on the machine and not only on the shape.
\method{} makes the executed stock transition the unit of decision (Fig.~\ref{fig:system}). At each
step, the policy, a coding agent (Codex~\cite{codex}), observes the current stock and its residuals, that is,
where material still remains and from which directions it is exposed, and proposes an operation, namely a
pose, a cutter, a strategy, and its machining parameters. The policy never writes coordinates. A deterministic
CAM compiler turns the operation into stock-conditioned G-code. A geometric simulator previews the cut, and
the candidate about to be committed is executed on the machine model. A retention gate commits the operation as a setup only if it is feasible
and improves the part. Because every committed
state has actually been executed, errors cannot accumulate silently across setups.

In the experiments, we audit learning-based CAM on the ABC and ShapeNet benchmarks with a machine simulator
and a held-out machine, and we show that geometric success substantially overstates machinability for
open-loop planners. We then separate what drives the loop and find that executing before committing helps
LLM and LLM-free policies, a training-free Residual policy suffices to order a fixed
pool of candidates, and on an open operation grammar \method{} outperforms rule-based, learned, and
beam-search policies (Tab.~\ref{tab:open}).

\noindent Our main contributions are summarized as follows:
\begin{itemize}[leftmargin=*,itemsep=1pt,topsep=2pt]
\item We propose \method{}, a closed-loop agentic CAM framework that executes each setup before
committing it, with a retention gate whose machine checks and revision operators keep programs valid at no measurable
IoU cost.
\item We build a machine-simulation audit for learning-based CAM benchmarks, with a held-out machine and
baseline-sensitivity controls, showing that geometric success substantially overstates machinability
for open-loop planners. \hyp{We release the machine models, tool assemblies, and replay scripts.}
\item A controlled study showing that executing before committing helps LLM and LLM-free policies, while an LLM
pays off only when it designs operations on an open operation grammar.
\end{itemize}

%% file: related_work.tex
\section{Related Work}
\subsection{CNC Machining and Manufacturing Planning}
CAM process planning turns a target shape into executable setups, tools, and toolpaths. Before learning-based methods, geometric process planning chose feasible
cutting directions and setups~\cite{tseng1991,sakurai1992,gologlu2004,hu2013,wang2020setup}.
With the development of deep learning, learning-based CAM predicts process decisions or the machining sequence itself,
starting from data- and knowledge-guided NC process planning~\cite{zhang2023capp}. CNC-Net~\cite{cncnet}
learns milling primitives through self-supervised shape reconstruction. Further, various works predict
orientations and parameters with Geo2Gcode~\cite{shape2gcode}, removal-volume sequences with
DeepMS~\cite{deepms}, and stock-conditioned toolpaths with CNCGen~\cite{cncgen}, and PrintAnything~\cite{printanything} does so for
3D printing. However, these methods plan open-loop and are scored on the simulated
part's geometry, not on whether a machine can execute the program.

\subsection{Agents and Feedback in Manufacturing}
LLM agents such as ReAct~\cite{react},
Reflexion~\cite{reflexion}, and Code as Policies~\cite{codeaspolicies} interleave reasoning, feedback,
and tool calls. However, they do not define a valid manufacturing state transition. Manufacturing agents
add domain tools. ToolCAD~\cite{toolcad} and AgentsCAD~\cite{agentscad} act on CAD engines and B-reps,
Design-to-Plan~\cite{designtoplan} sequences process plans from drawings, and
LLM-3D Print~\cite{llm3dprint} corrects printing defects from layer images. For CNC,
GLLM~\cite{gllm}, Zhang et al.~\cite{mergcode}, and Lee~\cite{lee2026gcode} generate and verify
LLM-authored G-code. Nevertheless, the LLM writes coordinates, and simulation checks only the finished
program. Beyond manufacturing, closed-loop self-supervision recovers complete shapes from partial
point clouds~\cite{aclspc}, and pretrained depth models supervise single depth image
completion~\cite{starrygazer}, but these loops refine geometry rather than a physical process. Moreover, our Learned policy distills search into a ranking, as in expert
iteration~\cite{exit} and AlphaZero~\cite{alphazero}. In this way,
\method{} lets the policy propose bounded operations, leaves coordinates to a deterministic CAM
compiler, and executes every operation before the retention gate commits it.

%% file: method.tex
\section{Method}
\label{sec:method}
In CAM, each operation's effect depends on the stock that earlier operations left, and material
removal is irreversible, so a gouge or a collision cannot be undone by a later setup. An operation
should be judged on the executed stock and on the machine before it becomes part of the
program. Therefore, we introduce \method{}, an agentic CAM framework that executes each operation
before committing it.

\subsection{\method{} Refinement Loop}
\begin{figure*}[t]
\centering
\includegraphics[width=.99\linewidth]{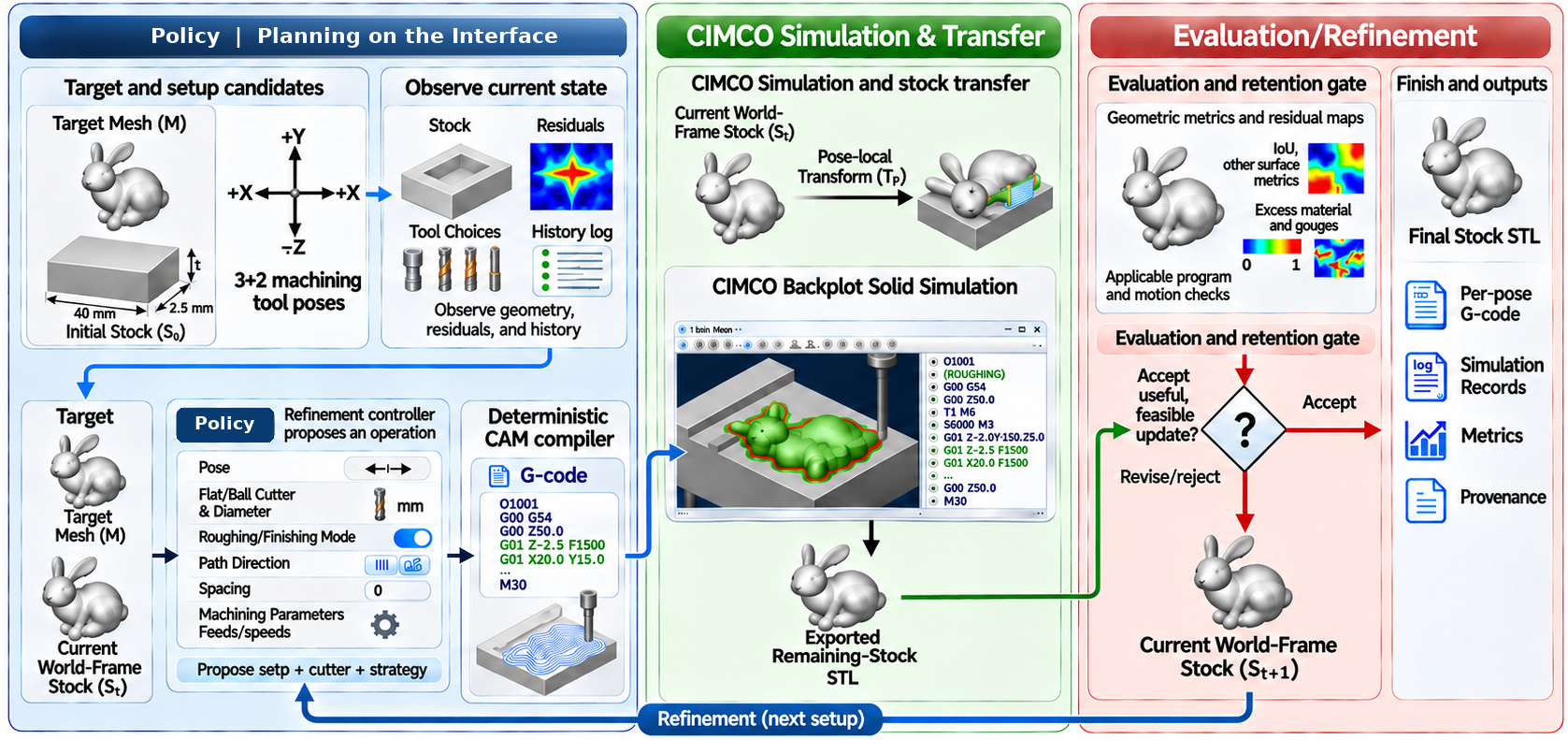}
\caption{\textbf{Overview of the \method{} refinement loop.} The policy observes the target mesh, the
current stock, its residuals, and the history log, and proposes an operation. The deterministic CAM
compiler emits G-code, CIMCO simulation exports the remaining stock, and the retention gate commits,
revises, or rejects the operation. The LLM policy is shown, and the other policies use the same
block. Shapes are illustrative.}
\label{fig:system}
\end{figure*}

An open-loop planner maps the target mesh $M\subset\mathbb{R}^3$ and the initial stock
$S_0\supseteq M$ to a whole program at once, without observing how each operation changes the stock.
Therefore, we formulate indexed 3+2 machining (fixed tool axis per operation, workpiece reoriented
between setups) as a refinement loop over the stock (Fig.~\ref{fig:system}). At refinement step $t$, the policy $\pi$ observes $o_t$, consisting of $M$, the current world-frame stock
$S_t$ and its residuals, the history log, and the remaining budget, and proposes an operation
\begin{equation}
 a_t=\pi(o_t)=(p_t,u_t,g_t,d_t,w_t,f_t),
 \label{eq:action}
\end{equation}
where $p$ is the indexed pose, $u$ the cutter, $g$ the strategy, $d$ the stepdown, $w$ the stepover,
and $f$ the feed settings. Then the deterministic
CAM compiler $C$ turns it into stock-conditioned G-code $G_t{=}C(a_t,S_t)$, so the policy never writes
coordinates. Simulating $G_t$ exports the pose-local remaining stock $\widetilde S$, which the
pose-local transform $T_p$ (Eq.~\ref{eq:pose}) brings back to the world frame as the preview
\begin{equation}
 \widehat S_{t+1}=S_t\cap T_p^{-1}(\widetilde S).
 \label{eq:transition}
\end{equation}
Finally, the retention gate sets $S_{t+1}{=}\widehat S_{t+1}$ if the preview is fresh, feasible, and
committed, and $S_{t+1}{=}S_t$ otherwise.
A preview from an earlier state cannot be committed after another update, so alternatives can be
evaluated without corrupting the accepted stock. Accordingly, every committed stock is the executed
result of the setups before it, and since the policy only builds on executed states, an error that
simulation can see cannot accumulate across setups.

\subsection{Retention Gate}
\label{sec:physical}
The retention gate applies two sets of checks. First, the geometric checks run on a fast CAMotics preview, compare $\widehat S_{t+1}$ with $M$, and return occupancy IoU, surface F1, squared Chamfer
distance (CD), bidirectional P95 distance (95th percentile of target-to-stock and stock-to-target
surface distances, in mm), signed residual and gouge volumes, and distances grouped by cardinal and
candidate-pose regions. They are combined into a quality score
\begin{equation}
 q(S)=2\,\mathrm{IoU}+\mathrm{F1}-\lambda_{\mathrm{CD}}\,\mathrm{CD}-\lambda_{\mathrm{P95}}\,\mathrm{P95},
 \label{eq:quality}
\end{equation}
computed between $S$ and $M$, with CD in units of $10^{-3}$, P95 in mm, $\lambda_{\mathrm{CD}}{=}0.12$,
and $\lambda_{\mathrm{P95}}{=}0.02$\,mm$^{-1}$, so that a 1\,mm P95 error costs as much as 0.01 IoU.
A preview passes when parsing, workspace, flute-depth reach, and gouge
checks pass (a gouge is material removed more than 0.25\,mm inside the target), $q(\widehat S_{t+1})>q(S_t)+10^{-4}$, and cumulative programmed feed and plunge time stays
within the budget $B{=}120$\,min. The target is the input specification, not held-out ground truth. Because the
gate and the evaluation share metrics, \hyp{$\lambda$ and all thresholds were set by hand and never tuned on the evaluated parts}, and every configuration is frozen before evaluation.

We further apply machine checks, because geometric checks certify what is removed, not whether a
machine can remove it. A candidate that passes the geometric checks is replayed from the current stock in CIMCO Machine Simulation on a
model of a real A/C 5-axis machine with the real tool assembly (measured
stick-out, shank, and holder) and a vise. The machine checks reject any holder, shank, spindle, or
fixture contact with stock or machine, any rapid move through material, and any axis over-travel,
and report each violation with its tool-path segment and colliding component. Three revision
operators are then tried in order, namely (i) extend reach, the same cutter at its long stick-out (planners
default to the short, rigid one, and the long one runs at \pv{0.6$\times$} feed), (ii) tilt, the
nearest pooled pose within 15$^\circ$ whose holder envelope clears the stock, and (iii) split,
masking the colliding segments and returning their region to the residual. A revised candidate
re-enters both checks. The machine checks run on CIMCO's own chained stock, and a final audit replays
the whole program, including inter-setup rapids and re-indexing, from raw stock. Because machine simulation is slow, CIMCO replays only the candidate that passes the geometric
checks and is selected for commit, not every preview.

\input{physical_table.tex}
\input{open_grammar_table.tex}
\subsection{Policies and Baselines}
\label{sec:policies}
\paragraph{Geometry and compilation.} Meshes are centered and scaled to a 40\,mm longest extent, and
the stock adds a 2.5\,mm margin. Six cardinal directions, up to twelve area-weighted dominant face
normals, and fixed oblique frames form up to 18 candidate 3+2 tool poses $p$, each a rigid transform
\begin{equation}
 T_p(x)=R_p\,x+t_p,
 \label{eq:pose}
\end{equation}
where $R_p\in SO(3)$ and $t_p\in\mathbb{R}^3$ map world coordinates to the pose-local frame with the cutter
along local $+Z$. No feature labels or preferred setups are given. The library has a
4\,mm flat end mill and flat and ball tools of 2, 1, and 0.5\,mm, and the 0.5\,mm tool with a modeled
45\,mm flute is an extended-reach finisher beyond catalogue tools. For a selected pose, the CAM compiler samples a target
height field with rays along local $-Z$, a disk maximum filter gives the flat-end cutter envelope and
a spherical offset the ball envelope. Roughing removes layered raster regions, finishing follows a
3D raster, and segments already cleared in the current stock are skipped.

\paragraph{Stepwise policies.} Every policy uses the same operation grammar and retention gate, at
most nine committed operations, budget $B$, and a cap on simulator calls. Candidates combine the
indexed poses of each part with a tool and strategy from a frozen coarse-to-fine table
(D4 flat roughing for the first three previews, then D2 and D1 ball finishing). \method{}-Residual
ranks candidates by Geo2Gcode-style surface visibility weighted by the residual mass on each pose,
previews its top three, and commits the best feasible one ($\le$13 previews). LLM order (fixed pool) uses an
LLM that calls the loop as tools to pick candidates from the pool, request previews, read
retention-gate feedback, and decide which fresh, feasible preview to commit or when to stop ($\le$54
previews). \method{}-Search previews up to nine
poses per step and commits the best gain ($\le$54). A random order control draws candidates uniformly
($\le$13).

\begin{figure*}[t]
\centering
\includegraphics[width=.84\linewidth]{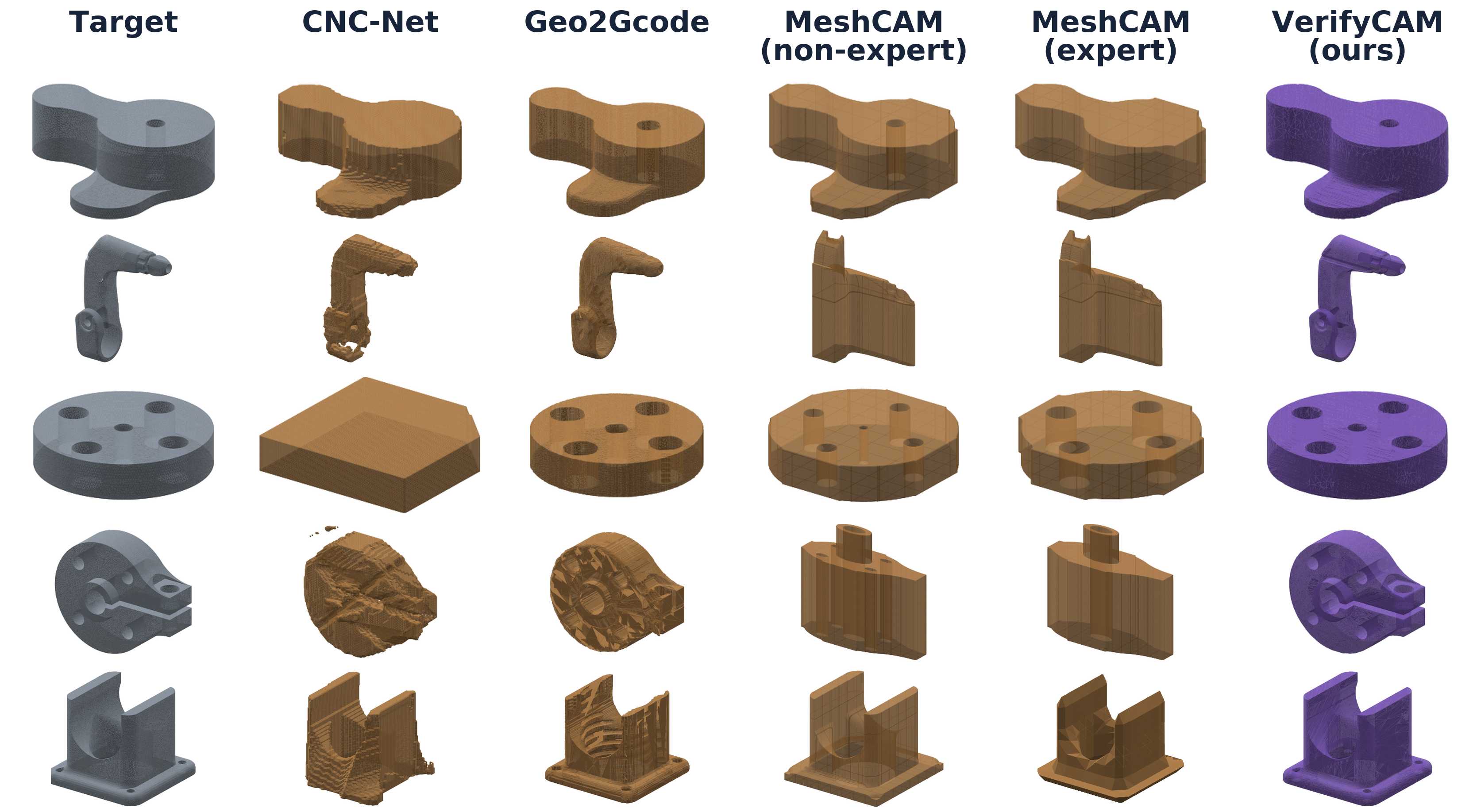}
\vspace{-0.6em}
\caption{\textbf{Qualitative comparison on ABC.} We visualize the target (gray), prior methods (orange), and
\method{} (purple). \method{} reproduces through-holes, slots, and bosses that the
baselines fill or erode.}
\label{fig:qualitative-sota}
\vspace{-0.4em}
\end{figure*}
\begin{figure*}[t]
\centering
\includegraphics[width=.84\linewidth]{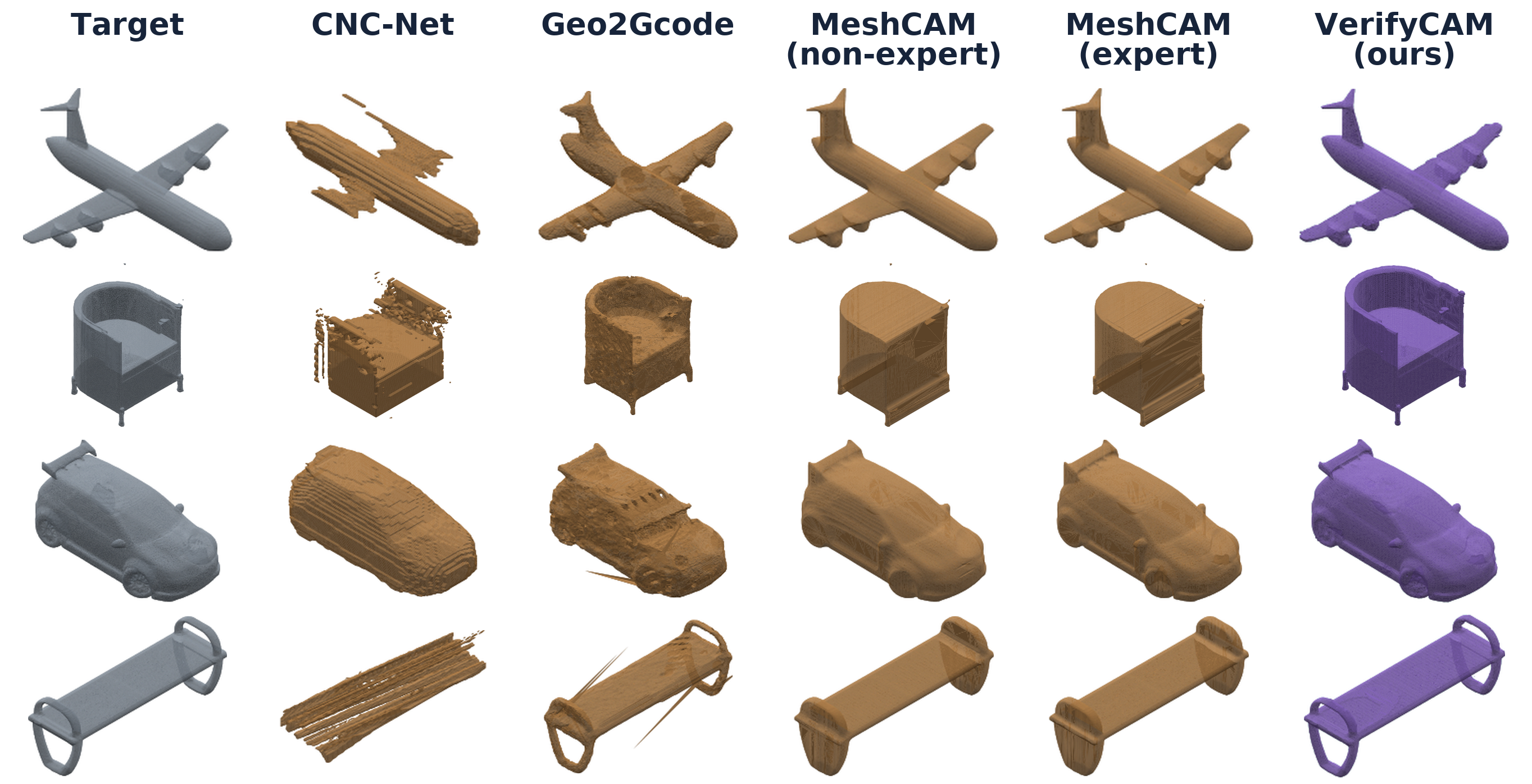}
\vspace{-0.6em}
\caption{\textbf{Qualitative comparison on ShapeNet.}
Single-direction CAM fills cavities and learning-based predictors break thin parts, while \method{} adds
setups where residuals remain.}
\label{fig:shapenet-comparison}
\vspace{-0.8em}
\end{figure*}
\input{sota_comparison_final.tex}
\paragraph{Learned policy.} A LightGBM LambdaRank model on geometric features of target, stock, and
pose, trained on the logged previews of ABC-50 with five-fold cross-validation by part, replaces the
residual order at the same preview budget. Its full-grammar variant (Tab.~\ref{tab:open}) adds
cutter, parameter, re-finish, and stop features and is trained the same way on logged full-grammar
previews of the Search runs, never on the evaluated part.

\input{policy_table_unified.tex}
\input{policy_curve_fig.tex}
\paragraph{Baselines.} Whole-plan selection keeps the best of seven fixed plans, and local search over plans repeatedly replaces the
setup whose removal lowers $q$ least (44 simulations). Both compare complete plans but never
condition the next choice on the stock produced.

\paragraph{Agentic closed loop (\method{}-Open).} LLM order uses the fixed pool
(Tabs.~\ref{tab:action}, \ref{tab:abc-detail}, \ref{tab:ablation}), and \method{}-Open is the same LLM
(\texttt{gpt-5.6-sol}, Codex CLI) on the open grammar, called the agentic closed loop when run without
a budget. After each committed setup, it receives the CIMCO residual per pose over all 48 frames,
directional P95 maps, gouge volume, and the committed program, and chooses the next
operation, whether to re-finish an earlier setup or to stop. Every operation passes the same retention gate, with at most nine setups, stopping below $10^{-3}$ IoU gain
or at 0.99. Execution also caught a bug in our own CAM compiler
(Fig.~\ref{fig:closed-loop-qual}b), and all reported runs postdate the fix.

%% file: physical_table.tex
\begin{table*}[t]
\centering\footnotesize
\setlength{\tabcolsep}{3.4pt}
\resizebox{\textwidth}{!}{%
\begin{tabular}{lcccccccccccccc}
\toprule
& & \multicolumn{3}{c}{Retention gate} & \multicolumn{4}{c}{ABC-50} & \multicolumn{3}{c}{ShapeNet-130} & Machinable-90 & \multicolumn{2}{c}{Held-out machine}\\
\cmidrule(lr){3-5}\cmidrule(lr){6-9}\cmidrule(lr){10-12}\cmidrule(lr){13-13}\cmidrule(lr){14-15}
Method & Loop & Geometric & Machine & Revision & IoU & Joint & Valid & PV-joint & IoU & Valid & PV-joint & PV-joint & Valid & PV-joint\\
\midrule
CNC-Net~\cite{cncnet} & \multirow{8}{*}{open} & -- & -- & -- & 0.824 & \pv{6.0} & \pv{52.0} & \pv{2.0} & 0.740 & \pv{46.9} & \pv{1.5} & \pv{2.2} & \pv{48.9} & \pv{2.2}\\
Geo2Gcode~\cite{shape2gcode} & & -- & -- & -- & 0.848 & \pv{10.0} & \pv{46.0} & \pv{4.0} & 0.773 & \pv{40.0} & \pv{1.5} & \pv{3.3} & \pv{41.1} & \pv{2.2}\\
\quad + long stick-out & & -- & -- & -- & 0.848 & \pv{10.0} & \pv{60.0} & \pv{6.0} & 0.773 & \pv{54.6} & \pv{2.3} & \pv{5.6} & \pv{56.7} & \pv{4.4}\\
MeshCAM (non-expert) & & -- & -- & -- & 0.783 & \pv{4.0} & \pv{64.0} & \pv{2.0} & 0.848 & \pv{58.5} & \pv{3.1} & \pv{3.3} & \pv{60.0} & \pv{2.2}\\
MeshCAM (expert) & & -- & -- & -- & 0.833 & \pv{12.0} & \pv{72.0} & \pv{8.0} & 0.876 & \pv{63.8} & \pv{4.6} & \pv{7.8} & \pv{65.6} & \pv{6.7}\\
\quad + long stick-out & & -- & -- & -- & 0.833 & \pv{12.0} & \pv{82.0} & \pv{10.0} & 0.876 & \pv{73.8} & \pv{5.4} & \pv{8.9} & \pv{78.9} & \pv{7.8}\\
Fusion 360 & & -- & -- & -- & \pv{0.903} & \pv{18.0} & \pv{92.0} & \pv{16.0} & \pv{0.874} & \pv{89.2} & \pv{7.7} & \pv{15.6} & \pv{87.8} & \pv{14.4}\\
One-shot LLM & & -- & -- & -- & 0.874 & 14.0 & \pv{58.0} & \pv{8.0} & \pv{0.847} & \pv{50.8} & \pv{3.8} & \pv{7.8} & \pv{52.2} & \pv{6.7}\\
\midrule
LLM order (fixed pool) & \multirow{5}{*}{closed, fixed pool} & $\checkmark$ & -- & -- & 0.912 & 52.0 & \pv{74.0} & \pv{40.0} & \pv{0.886} & \pv{66.2} & \pv{20.0} & \pv{35.6} & \pv{67.8} & \pv{31.1}\\
Residual policy & & $\checkmark$ & -- & -- & 0.939 & 68.0 & \pv{78.0} & \pv{54.0} & \pv{0.897} & \pv{70.0} & \pv{26.2} & \pv{51.1} & \pv{72.2} & \pv{45.6}\\
Residual policy & & $\checkmark$ & $\checkmark$ & -- & \pv{0.928} & \pv{60.0} & 100 & \pv{60.0} & \pv{0.884} & 100 & \pv{30.0} & \pv{56.7} & \pv{93.3} & \pv{53.3}\\
LLM order (fixed pool) & & $\checkmark$ & $\checkmark$ & $\checkmark$ & \pv{0.909} & \pv{50.0} & 100 & \pv{50.0} & \pv{0.883} & 100 & \pv{27.7} & \pv{46.7} & \pv{92.2} & \pv{43.3}\\
Residual policy & & $\checkmark$ & $\checkmark$ & $\checkmark$ & \pv{0.936} & \pv{66.0} & 100 & \pv{66.0} & \pv{0.894} & 100 & \pv{34.6} & \pv{63.3} & \pv{94.4} & \pv{60.0}\\
\midrule
\rowcolor{oursrow}\textbf{\method{}-Open (ours)} & closed, open grammar & $\checkmark$ & $\checkmark$ & $\checkmark$ & \textbf{0.941} & \textbf{78.0} & 100 & \textbf{78.0} & \textbf{0.899} & 100 & \textbf{40.0} & \textbf{71.1} & 96.7 & 67.8\\
\midrule
\rowcolor{oursrow}\textbf{\method{}-Open (ours)}$^\dagger$ & closed, open grammar, no $B$ & $\checkmark$ & $\checkmark$ & $\checkmark$ & \textbf{0.990} & \textbf{100.0} & 100 & \textbf{100.0} & \textbf{0.945} & 100 & \textbf{65.4} & \textbf{96.7} & \textbf{97.8} & \textbf{94.4}\\
\bottomrule
\end{tabular}}
\vspace{-0.5em}
\caption{\textbf{Machine-simulation audit.} Every final program is replayed in CIMCO on a model of a real A/C
5-axis machine with real tool, holder, and vise models. Machinable-90: watertight single-body parts. The last two columns use a held-out DMG Mori DMU 65 monoBlock. Valid: passes the
machine checks. PV-joint: joint success and valid (Sec.~\ref{sec:exp-setup}). $^\dagger$Without budget $B$, with the
extended-reach 0.5\,mm finisher.}
\label{tab:physical}
\vspace{-1em}
\end{table*}

%% file: open_grammar_table.tex
\begin{table}[t]
\centering\footnotesize
\setlength{\tabcolsep}{2.0pt}
\resizebox{\linewidth}{!}{%
\begin{tabular}{lcccccccc}
\toprule
& \multicolumn{3}{c}{Budget $B$} & \multicolumn{3}{c}{\begin{tabular}[b]{@{}c@{}}No budget,\\real tools\end{tabular}} & \multicolumn{2}{c}{\begin{tabular}[b]{@{}c@{}}No budget,\\ext.\ reach\end{tabular}}\\
\cmidrule(lr){2-4}\cmidrule(lr){5-7}\cmidrule(lr){8-9}
& & & & & \multicolumn{2}{c}{IoU} & \multicolumn{2}{c}{IoU}\\
\cmidrule(lr){6-7}\cmidrule(lr){8-9}
Policy & PV-joint & \begin{tabular}[b]{@{}c@{}}Simu-\\lations\end{tabular} & Minutes & PV-joint & ABC & ShapeNet & ABC & ShapeNet\\
\midrule
Rule-based & 58.9 & 24 & 21 & 82.2 & 0.951 & 0.901 & 0.962 & 0.915\\
Learned & 62.2 & 23 & 20 & 85.6 & 0.958 & 0.909 & 0.970 & 0.922\\
Beam search & 65.6 & 118 & 94 & 87.8 & 0.962 & 0.913 & 0.973 & 0.926\\
\midrule
\rowcolor{oursrow}\textbf{\method{} (ours)} & \textbf{71.1} & 22 & 37 & \textbf{94.4} & \textbf{0.981} & \textbf{0.931} & \textbf{0.990} & \textbf{0.945}\\
\bottomrule
\end{tabular}}
\vspace{-0.5em}
\caption{\textbf{Policies on the open operation grammar.} All runs use CIMCO, and only the policy differs.
PV-joint is on Machinable-90, and minutes are wall-clock per part.}
\label{tab:open}
\vspace{-1em}
\end{table}

%% file: sota_comparison_final.tex
\begin{table}[t]
\centering\footnotesize
\setlength{\tabcolsep}{2.5pt}
\resizebox{\linewidth}{!}{%
\begin{tabular}{lcccccc}
\toprule
& \multicolumn{3}{c}{ABC-50} & \multicolumn{3}{c}{ShapeNet-130}\\
\cmidrule(lr){2-4}\cmidrule(lr){5-7}
Method & IoU$\uparrow$ & CD$\downarrow$ & NC$\uparrow$ & IoU$\uparrow$ & CD$\downarrow$ & NC$\uparrow$\\
\midrule
CNC-Net~\cite{cncnet} & 0.824 & 0.509 & 0.893 & 0.740 & 1.562 & 0.863 \\
Geo2Gcode~\cite{shape2gcode} & 0.848 & 0.460 & 0.922 & 0.773 & 0.669 & 0.880 \\
MeshCAM (non-expert) & 0.783 & 1.474 & 0.868 & 0.848 & 0.993 & 0.930 \\
MeshCAM (expert) & 0.833 & 0.555 & 0.910 & 0.876 & 0.920 & 0.942 \\
\midrule
\rowcolor{oursrow}\textbf{\method{} (ours)} & \textbf{0.990} & \textbf{0.102} & \textbf{0.964} & \textbf{0.945} & \textbf{0.120} & \textbf{0.963}\\
\bottomrule
\end{tabular}}
\vspace{-0.5em}
\caption{\textbf{Comparison with prior CAM.}}
\label{tab:sota}
\vspace{-0.8em}
\end{table}

%% file: policy_table_unified.tex
\begin{table*}[t]
\centering\footnotesize
\setlength{\tabcolsep}{3.4pt}
\resizebox{\textwidth}{!}{%
\begin{tabular}{llccccccc}
\toprule
& & \multicolumn{2}{c}{ABC-50} & \multicolumn{2}{c}{ShapeNet-130} & Machinable-90 & & \\
\cmidrule(lr){3-4}\cmidrule(lr){5-6}\cmidrule(lr){7-7}
Policy & Setting & Joint & IoU & Joint & IoU & Joint & \begin{tabular}[b]{@{}c@{}}Simulations\\(CPU min)\end{tabular} & \begin{tabular}[b]{@{}c@{}}API\\cost (\$)\end{tabular}\\
\midrule
One-shot LLM & plan, executed once & 14.0 & 0.874 & 6.3 & 0.847 & 11.5 & 7.8 (5) & 0.08\\
Directional greedy & one preview per frame & 36.0 & 0.909 & 17.9 & 0.868 & 32.8 & 7.9 (5) & 0\\
MeshCAM (expert) & original output & \pv{12.0} & 0.833 & 7.8 & 0.876 & 13.2 & 0 (0) & 0\\
Geo2Gcode & original output & \pv{10.0} & 0.848 & 8.9 & 0.773 & 16.5 & 0 (0) & 0\\
\midrule
Residual & plan & 30.0 & 0.928 & 14.6 & 0.868 & 27.8 & 42 (29) & 0\\
Residual & plan + gate & 32.0 & 0.928 & 17.7 & 0.868 & 30.0 & 42 (29) & 0\\
Residual & plan search + gate & 38.0 & 0.932 & 20.8 & 0.874 & 35.6 & 44 (30) & 0\\
Residual & step & 42.0 & 0.935 & 21.5 & 0.880 & 38.9 & 44 (30) & 0\\
Residual & step + gate & 52.0 & 0.935 & 29.2 & 0.880 & 50.0 & 44 (30) & 0\\
\midrule
Random order & step + gate, $\le$13 & 33.9 & 0.923 & 19.8 & 0.865 & 31.9 & 13 (9) & 0\\
Residual & step + gate, $\le$13 & 68.0 & 0.939 & \pv{36.2} & \pv{0.897} & \pv{63.3} & 11.4 (\pv{8}) & 0\\
LLM order (fixed pool) & step + gate, $\le$54 & 52.0 & 0.912 & \pv{28.5} & \pv{0.886} & \pv{48.9} & 12.4 (\pv{9}) & \pv{0.48}\\
Learned & step + gate, $\le$13 & 75.0 & 0.947 & \pv{38.5} & \pv{0.900} & \pv{68.3} & 9.9 (\pv{7}) & 0\\
Search & step + gate, $\le$54 & 60.0 & 0.923 & \pv{32.3} & \pv{0.884} & \pv{56.7} & 42.4 (\pv{29}) & 0\\
\midrule
\rowcolor{oursrow}\textbf{\method{} (ours)} & budget-free$^\dagger$ & \textbf{100.0} & \textbf{0.990} & \textbf{65.4} & \textbf{0.945} & \textbf{96.7} & \pv{38} (\pv{260}) & \pv{1.92}\\
\bottomrule
\end{tabular}}
\vspace{-0.5em}
\caption{\textbf{Controlled policy comparison} (joint success in \%). Rows use CAMotics under budget $B$,
except the original baseline outputs and the last row. Plan/step: whole plan or stepwise, gate: retention
gate, $\le k$: simulator-call cap. $^\dagger$In CIMCO with the extended-reach finisher.}
\label{tab:action}
\vspace{-1em}
\end{table*}

%% file: policy_curve_fig.tex
\begin{figure*}[t]
\centering
\includegraphics[width=.76\linewidth]{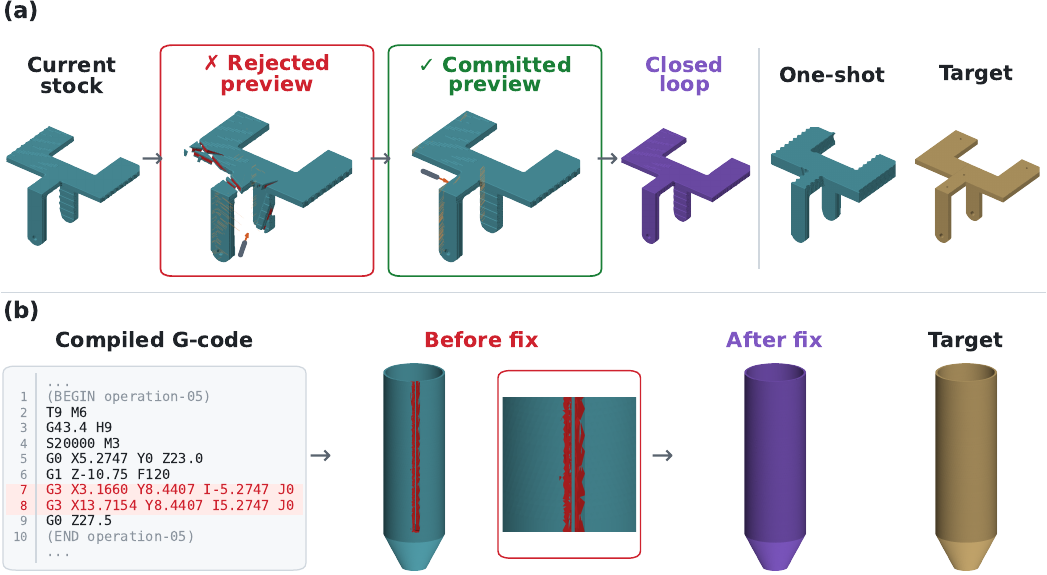}
\vspace{-1.0em}
\caption{\textbf{Why execution must be checked before committing.} Red marks material cut below the
target. \textbf{(a)}~A gouging preview of the LLM policy is rejected before commit and re-planned, whereas a
one-shot plan leaves excess stock. \textbf{(b)}~Execution exposes a bug in our CAM compiler, arc centres in
the wrong frame (red lines), which was fixed before all reported runs.}
\label{fig:closed-loop-qual}
\vspace{-0.8em}
\end{figure*}

%% file: experiments.tex
\section{Experiments}
\label{sec:exp}

\input{ablation_table.tex}
\subsection{Datasets, Metrics, and Implementation}\label{sec:exp-setup}
\paragraph{Datasets.} We use the 50 ABC~\cite{abc} CAD models (ABC-50) and the 130 ShapeNet~\cite{shapenet}
test shapes (ShapeNet-130, 10 per category) of CNC-Net~\cite{cncnet} and Geo2Gcode~\cite{shape2gcode}, and report results on both.
Many ShapeNet meshes are open or split into several bodies, so cutting them from one block is
ambiguous. For pooled machinability statistics, we therefore use Machinable-90, the 50 ABC parts and the
40 ShapeNet shapes that are watertight single bodies.

\input{policy_abc_detail_table.tex}
\paragraph{Metrics.} We report four metrics on the final simulated stock.
(i) Geometric fidelity follows CNC-Net~\cite{cncnet} with occupancy IoU and F1 in a fixed $256^3$ cube, and
Chamfer distance (CD, $\times10^3$) and normal consistency (NC) on 8{,}000 surface samples.
(ii) Joint success requires IoU${\geq}0.90$, F1${\geq}0.95$, CD${\leq}0.05$, P95${\leq}0.40$\,mm, all
geometric checks, and the budget $B{=}120$\,min.
(iii) Validity requires passing the machine checks in a CIMCO replay (Sec.~\ref{sec:physical}).
(iv) PV-joint, our main metric, requires both joint success and validity, so it counts a part only if
its program also passes machine simulation.
Non-integer percentages average three
runs, and intervals use paired part-bootstrap resamples.

\paragraph{Implementation.} Machine simulation uses CIMCO Edit 2024 with a Fanuc Milling control. The
main machine is a CIMCO model of a real A/C 5-axis table-table machine (A ${\pm}110^\circ$, C unlimited), and the
held-out machine is a DMG Mori DMU 65 monoBlock. The CIMCO tool
library holds 4\,mm flat, 2\,mm flat and ball, and 0.5\,mm flat and ball end mills with a 60\,mm
stick-out on a common $\varnothing$12$\times$40\,mm holder. \hyp{The base is parted off after the last
setup, outside the simulation.}
Policy-study previews use CAMotics~\cite{camotics} 1.2.0 at 0.125\,mm. The \method{} policy is \texttt{gpt-5.6-sol} (medium
reasoning) via Codex CLI 0.162.1, with a schema-constrained operation space and no shell or web
access.

\subsection{Comparison with Prior CAM}
\label{sec:fidelity}
In this section, we qualitatively and quantitatively compare \method{} with the learning-based CNC-Net
and Geo2Gcode and the commercial MeshCAM. As shown in Figs.~\ref{fig:qualitative-sota} and
\ref{fig:shapenet-comparison}, CNC-Net and Geo2Gcode predict the whole program from the target alone,
so a misplaced cut erodes holes or breaks thin parts, and no later cut can repair it. MeshCAM
machines from a single direction, so it fills cavities that the tool cannot reach. In contrast,
\method{} observes the executed stock after every setup and adds a setup where residual material
remains, which recovers through-holes, slots, and thin features. Moreover, \method{} improves IoU, CD,
and NC on both benchmarks (Tab.~\ref{tab:sota}). Although Tab.~\ref{tab:sota} uses the budget-free
setting, the gain largely holds under budget $B$ with real tools (0.941 vs.\ 0.848 IoU of Geo2Gcode on ABC,
Tab.~\ref{tab:physical}). Therefore, refining from the executed stock, rather than predicting the
program at once, recovers the features that open-loop CAM loses.

\subsection{Machine-Simulation Audit}
\label{sec:machinability}
In this section, we replay every final program on the A/C 5-axis machine (Tab.~\ref{tab:physical}).
For each baseline, we execute its output toolpaths in CIMCO, which removes stock along the tool
motion from the same raw stock with the same tools and holder\hyp{ and workholding}. Geo2Gcode outputs
G-code directly, and CNC-Net primitives are first compiled into toolpaths by our CAM compiler.
Planners with machine checks are valid on this machine by construction, so the held-out DMG Mori DMU
65 monoBlock, never used during planning, is the decisive test.
Geometric success overstates machinability for every planner that never executes its operations on a
machine, as only \pv{46\%} of Geo2Gcode and \pv{72\%} of expert MeshCAM programs are valid on ABC-50. The
dominant failure is holder contact with the current stock and vise, which no geometric metric sees and
MeshCAM's finished-part holder check misses. The gap is not an artifact of our setup, since it survives long
stick-outs and the held-out machine, and it is smallest for Fusion 360, which checks the holder against
the current stock. Geometric checks alone do not fix it, while machine checks in the retention gate raise
PV-joint by \pv{12.2} points. On the held-out machine, \method{}-Open stays valid on 96.7\% of Machinable-90 parts and reaches
67.8\% PV-joint, against at most \pv{14.4\%} for open-loop planners. Therefore, machinability cannot be read from the final geometry, and it must be
verified on the machine before each operation is committed.

\subsection{Comparison of Policies}
\label{sec:agentic}
In this section, all policies share \method{}'s open grammar, loop, retention gate, and stopping rule
(Tab.~\ref{tab:open}). Rule-based and learned policies apply fixed heuristics, and beam search (width 4,
depth 2) relies on brute force. In contrast, \method{} designs each operation from the executed stock
and gate feedback, so it is best in every setting with a fifth of the simulations of beam search.
Therefore, the LLM pays off when it designs operations rather than orders them.

\subsection{Ablation Study}
\label{sec:policy}
In this section, we ablate the policy, the preview, and the retention gate. Executing before committing makes the loop work, as Residual rises from 30\% joint success on ABC-50
as a whole plan to 52\% when each step is executed and gated (Tab.~\ref{tab:action}), and removing the preview or the retention gate sharply reduces this gain
(Tab.~\ref{tab:ablation}, Fig.~\ref{fig:closed-loop-qual}a). The $\le k$ rows do better with fewer simulations because they follow the coarse-to-fine ranking, whereas
greedy best-$q$ commits \hyp{favor large early cuts}. An LLM is not needed for ordering, since on a fixed pool, the LLM-free Residual and Learned policies outperform
LLM order (Tabs.~\ref{tab:action}, \ref{tab:abc-detail}). Therefore, ordering needs execution, not an LLM.

%% file: ablation_table.tex
\begin{table}[t]
\centering\footnotesize
\setlength{\tabcolsep}{2.2pt}
\resizebox{\linewidth}{!}{%
\begin{tabular}{lcccccc}
\toprule
& \multicolumn{2}{c}{ABC-50} & \multicolumn{2}{c}{ShapeNet-130} & & \\
\cmidrule(lr){2-3}\cmidrule(lr){4-5}
Variant & Joint$\uparrow$ & IoU$\uparrow$ & Joint$\uparrow$ & IoU$\uparrow$ & \begin{tabular}[b]{@{}c@{}}API\\cost (\$)\end{tabular} & \begin{tabular}[b]{@{}c@{}}$\Delta$ pooled\\{[95\% CI]}\end{tabular}\\
\midrule
w/o preview & 22.5 & 0.916 & 12.1 & 0.858 & 0.19 & $-$20.2 [$-$26.3, $-$14.0]\\
w/o retention gate & 35.3 & 0.925 & 18.7 & 0.869 & 0.45 & $-$11.9 [$-$17.9, $-$6.0]\\
w/o stock observation & 40.7 & 0.930 & 22.3 & 0.876 & 0.41 & $-$7.8 [$-$13.5, $-$2.2]\\
w/o residual maps & 51.2 & 0.936 & 28.7 & 0.888 & 0.43 & $-$0.2 [$-$4.3, +4.0]\\
\midrule
Qwen3-235B-A22B & 48.5 & 0.931 & 27.1 & 0.884 & 0.07 & $-$2.0 [$-$6.5, +2.5]\\
Qwen3-8B & 29.1 & 0.918 & 16.1 & 0.865 & 0.02 & $-$15.4 [$-$21.3, $-$9.6]\\
\midrule
LLM order (fixed pool) & 52.0 & 0.912 & 28.5 & 0.886 & 0.48 & --\\
\bottomrule
\end{tabular}}
\vspace{-0.5em}
\caption{\textbf{Ablation on the fixed pool} (joint success in \%, CAMotics, budget $B$). Qwen3 rows replace the LLM. $\Delta$ pooled: change vs.\ LLM order.}
\label{tab:ablation}
\vspace{-1em}
\end{table}

%% file: policy_abc_detail_table.tex
\begin{table}[t]
\centering\footnotesize
\setlength{\tabcolsep}{2.6pt}
\resizebox{\linewidth}{!}{%
\begin{tabular}{lcccccc}
\toprule
Policy & Joint$\uparrow$ & IoU$\uparrow$ & F1$\uparrow$ & CD$\downarrow$ & Time$\downarrow$ & vs.\ LLM order\\
\midrule
One-shot LLM & 7 (14\%) & 0.874 & 0.927 & 0.124 & 99.3 & 3\,:\,22\\
Directional greedy & 18 (36\%) & 0.909 & 0.948 & 0.047 & 70.7 & 4\,:\,12\\
Residual & \textbf{34 (68\%)} & \textbf{0.939} & \textbf{0.968} & \textbf{0.021} & 74.0 & 10\,:\,2\\
Search & 30 (60\%) & 0.923 & 0.958 & 0.031 & \textbf{64.7} & 6\,:\,2\\
\midrule
LLM order (fixed pool) & 26 (52\%) & 0.912 & 0.953 & 0.038 & 66.0 & --\\
\bottomrule
\end{tabular}}
\vspace{-0.5em}
\caption{\textbf{Policy detail on ABC-50} (CAMotics, budget $B$). CD: median. Time: programmed feed minutes.
vs.\ LLM order: parts only this policy / only LLM order solves.}
\label{tab:abc-detail}
\vspace{-1em}
\end{table}

%% file: conclusion.tex
\section{Conclusion}
In this paper, we propose \method{}, a closed-loop agentic CAM framework that executes each operation
in simulation before the retention gate commits it. We also introduce a machine-simulation audit of learning-based CAM benchmarks,
which shows that geometric success substantially overstates machinability for open-loop planners. Our
experiments demonstrate that executing before committing helps LLM and LLM-free policies, and that the LLM pays off
when it designs operations on an open operation grammar.

\paragraph{Limitations and future work.} Our evaluation uses two simulated machines without physical
cutting trials, \hyp{does not simulate the final parting of the sacrificial base,} and the
open-grammar gain rests on one closed LLM, while a small open-weight LLM loses 15.4 points
(Tab.~\ref{tab:ablation}). The retention gate also optimizes the geometric metrics used for evaluation,
and the budget-free results use an extended-reach finisher. Future work includes cutting trials,
simultaneous five-axis machining, fixture planning, open-weight LLMs, and component ablations of \method{}-Open.

%% file: supp_assets/grid_counts.tex
\newcommand{\abcN}{31}\newcommand{\snN}{54}
\newcommand{\abcP}{4}\newcommand{\snP}{3}

%% file: appendix.tex
\noindent This appendix provides details and additional results that do not fit in the
main text. It is organized as follows.
\begin{itemize}[leftmargin=*,itemsep=0pt,topsep=2pt]
\item \cref{sec:s-compiler}: details of the deterministic CAM compiler.
\item \cref{sec:s-loop}: details of the refinement loop and the retention gate.
\item \cref{sec:s-grammar}: the operation grammar, the policy prompt, and an example trace.
\item \cref{sec:s-machine}: the machine, tool, and simulator setup.
\item \cref{sec:s-progress}: setup-by-setup execution examples.
\item \cref{sec:s-abc}: additional qualitative results on ABC-50.
\item \cref{sec:s-shapenet}: additional qualitative results on ShapeNet.
\item \cref{sec:s-limit}: broader impact.
\end{itemize}

\section{Details of the CAM Compiler}
\label{sec:s-compiler}
The policy never writes coordinates. It proposes an operation
$a_t=(p_t,u_t,g_t,d_t,w_t,f_t,\theta_t)$, with the fields of Eq.~\eqref{eq:action} and $\theta_t$ the
remaining fields of \cref{tab:s-grammar} (grid pitch $h$, path family and direction, scallop,
allowance, spindle), and the deterministic CAM compiler $C$
turns it into stock-conditioned G-code $G_t=C(a_t,S_t)$. Alg.~\ref{alg:compiler} summarizes the
compiler. For the selected pose $p$, all geometry is first mapped into the pose-local frame by
$T_p$ (Eq.~\eqref{eq:pose}), so that the cutter always points along local $+Z$. The target
is sampled as a height field by casting rays along local $-Z$ on a regular grid of pitch $h$. The cutter envelope converts this height field into the lowest admissible tool
tip height. A disk maximum filter of the cutter radius gives the envelope of a flat end mill, and a
spherical offset gives that of a ball end mill, so the tool never enters the target from this pose.
Roughing removes the material above the envelope plus the allowance in layers spaced by the
stepdown. Finishing follows the envelope with parallel, crosshatch, or waterline passes spaced by
the stepover, or by a curvature-adaptive stepover when a target scallop is given. Fitted arcs are
emitted as G2/G3 and free-form curves as splines (G1 for CAMotics). Because the compiler
is conditioned on the current stock $S_t$, any segment that would only cut air is skipped, so
later setups machine only the material left by earlier ones.

\begin{algo*}[t]
\centering
\fbox{\begin{minipage}{.97\linewidth}\footnotesize
\begin{tabbing}
\hspace{1.4em}\=\hspace{1.4em}\=\hspace{1.4em}\=\kill
\textbf{Input:} target mesh $M$, current world-frame stock $S_t$, operation $a=(p,u,g,d,w,f,\theta)$\\
\textbf{Output:} G-code program $G$ for one indexed 3+2 setup\\[2pt]
1:\> $M_p\leftarrow T_p(M)$,\; $S_p\leftarrow T_p(S_t)$ \cmt{pose-local frame, cutter along $+Z$}\\
2:\> $H(x,y)\leftarrow$ highest hit of a ray along $-Z$ on $M_p$ at grid pitch $h$ \cmt{target height field}\\
3:\> \textbf{if} $u$ is a flat end mill \textbf{then} $E\leftarrow \mathrm{MaxFilter}_{\mathrm{disk}(r_u)}(H)$ \cmt{else spherical offset}\\
4:\> \textbf{else} $E(x,y)\leftarrow \max_{\|(x',y')-(x,y)\|\le r_u}\big[H(x',y')+\sqrt{r_u^2-\|(x,y)-(x',y')\|^2}\big]-r_u$\\
5:\> $G\leftarrow$ header (work offset, tool change to $u$, spindle speed)\\
6:\> \textbf{if} $g$ includes roughing \textbf{then}\\
7:\>\> \textbf{for} $z$ from the stock top down to $\min E$ in steps of $d$ \textbf{do}\\
8:\>\>\> region $R_z\leftarrow\{(x,y): E(x,y)<z\}\cap\{\text{material of }S_p\text{ above }z\}$\\
9:\>\>\> append passes over $R_z$ (allowance from $\theta$) with spacing $w\cdot 2r_u$ and feed $f$ \cmt{skip cleared segments}\\
10:\> \textbf{if} $g$ includes finishing \textbf{then}\\
11:\>\> append passes that follow $E$ (path family and direction from $\theta$), spaced by $w\cdot 2r_u$ or\\
\>\> by the scallop-adaptive stepover \cmt{only where $S_p$ lies above $E$}\\
12:\> link passes with retracts and rapids above the stock; fit G2/G3 arcs and splines; \textbf{return} $G$
\end{tabbing}
\end{minipage}}
\captionof{algo}{\textbf{Deterministic CAM compiler $C(a,S_t)$.} The compiler is identical for every policy.}
\label{alg:compiler}
\end{algo*}

\section{Details of the Refinement Loop}
\label{sec:s-loop}
Alg.~\ref{alg:loop} gives the full refinement loop of \method{}, including the retention gate and the
revision operators of \cref{sec:physical}. A preview never changes the committed stock, so
the policy can preview several alternatives from the same state before it commits one. A preview
is tied to the stock revision it was computed from and can be committed at most once. Only the
preview selected for commit is replayed in CIMCO, because machine simulation is much slower than
the geometric preview. The checks applied by the gate are listed in \cref{tab:s-gate}.

\begin{algo*}[t]
\centering
\fbox{\begin{minipage}{.97\linewidth}\footnotesize
\begin{tabbing}
\hspace{1.4em}\=\hspace{1.4em}\=\hspace{1.4em}\=\hspace{1.4em}\=\hspace{1.4em}\=\kill
\textbf{Input:} target $M$, raw stock $S_0$, policy $\pi$, budget $B$, at most $K{=}9$ committed setups, simulator-call cap\\
\textbf{Output:} committed program $\mathcal{G}$ and final stock $S_T$\\[2pt]
1:\> $t\leftarrow 0$,\; $\mathcal{G}\leftarrow[\,]$\\
2:\> \textbf{while} $|\mathcal{G}|<K$ \textbf{do}\\
3:\>\> $o_t\leftarrow(M,S_t,\text{residuals of }S_t,\text{history},\text{remaining budget})$\\
4:\>\> $a\leftarrow\pi(o_t)$; \textbf{if} $a=\textsc{Stop}$ \textbf{then break}\\
5:\>\> $G\leftarrow C(a,S_t)$; $\widetilde S\leftarrow\textsc{Simulate}(G)$; $\widehat S\leftarrow S_t\cap T_p^{-1}(\widetilde S)$ \cmt{preview, Eq.~2}\\
6:\>\> \textbf{if not} \textsc{Geo}$(G,\widehat S,S_t)$ \textbf{then} reject, return feedback to $\pi$; \textbf{continue} \cmt{all geometric checks}\\
7:\>\> \textbf{if} $\pi$ commits this preview \textbf{and} it is fresh (computed from $S_t$, not yet committed) \textbf{then}\\
8:\>\>\> $\mathit{ok}\leftarrow$ \textbf{false}\\
9:\>\>\> \textbf{for} $G'\in[\,G,\ \textsc{ExtendReach}(G),\ \textsc{Tilt}(G),\ \textsc{Split}(G)\,]$ \textbf{do} \cmt{revisions in order}\\
10:\>\>\>\> \textbf{if} $G'\neq G$ \textbf{then} re-preview $\widehat S'$ of $G'$; \textbf{if not} \textsc{Geo}$(G',\widehat S',S_t)$ \textbf{then continue}\\
11:\>\>\>\> \textbf{if} \textsc{Machine}$_{\text{CIMCO}}(G',S_t)$ \textbf{then}\\
12:\>\>\>\>\> $S_{t+1}\leftarrow$ CIMCO stock after $G'$; $\mathcal{G}\leftarrow\mathcal{G}\oplus G'$; charge time of $G'$ to $B$\\
13:\>\>\>\>\> $t\leftarrow t{+}1$; $\mathit{ok}\leftarrow$ \textbf{true}; \textbf{break}\\
14:\>\>\> \textbf{if not} $\mathit{ok}$ \textbf{then} reject and report the colliding segment and component to $\pi$\\
15:\>\> \method{}-Open stops when the IoU gain is below $10^{-3}$ or IoU reaches 0.99\\
16:\> final audit: replay all of $\mathcal{G}$ from $S_0$ in CIMCO, including inter-setup rapids and re-indexing\\
17:\> \textbf{return} $\mathcal{G}$, $S_T$
\end{tabbing}
\end{minipage}}
\captionof{algo}{\textbf{\method{} refinement loop with the retention gate.} \textsc{Geo} and
\textsc{Machine} are the two check sets of \cref{tab:s-gate}. Gate variants of Tab.~1 of the main
paper skip line 11 or the revisions. Other policies stop on \textsc{Stop}, at $K$, or at the budget
or call cap.}
\label{alg:loop}
\end{algo*}

\begin{table}[t]
\centering\footnotesize
\setlength{\tabcolsep}{4pt}
\begin{tabular}{@{}p{.25\linewidth}p{.68\linewidth}@{}}
\toprule
Check & Rejects a candidate if \\
\midrule
\multicolumn{2}{@{}l}{\textit{Geometric checks (CAMotics preview)}}\\
Parse & the G-code cannot be parsed or simulated \\
Workspace & a move leaves the pose-local workspace \\
Reach & the cut needs more than the flute length \\
Gouge & material is removed more than 0.25\,mm inside $M$ \\
Improvement & $q(\widehat S_{t+1})\le q(S_t)+10^{-4}$ (Eq.~3) \\
Budget & programmed feed and plunge time exceeds $B{=}120$\,min \\
\midrule
\multicolumn{2}{@{}l}{\textit{Machine checks (CIMCO machine simulation)}}\\
Collision & the holder, shank, spindle, or fixture touches stock or machine \\
Rapid & a rapid move passes through material \\
Over-travel & a machine axis exceeds its limit \\
\bottomrule
\end{tabular}
\vspace{-0.5em}
\caption{\textbf{Checks of the retention gate.} Machine checks run only on the candidate selected for commit.}
\label{tab:s-gate}
\vspace{-1em}
\end{table}

\section{Operation Grammar and Policy Prompt}
\label{sec:s-grammar}
On the fixed pool, a policy only orders candidates whose tool, strategy, and parameters are frozen.
On the open grammar, \method{}-Open sets every field of the operation itself (\cref{tab:s-grammar}).
The LLM returns one schema-constrained action per turn, namely observing the state, previewing an
operation, committing a fresh preview, or finishing, and it has no shell or web access. Arguments outside the listed ranges
are rejected before compilation.

\par\medskip\noindent\begin{minipage}{\linewidth}
\centering\footnotesize
\setlength{\tabcolsep}{4pt}
\begin{tabular}{@{}lp{.6\linewidth}@{}}
\toprule
Field & Values \\
\midrule
Pose $p$ & one of the candidate indexed poses of the part \\
Cutter $u$ & D4 flat; D2, D1, D0.5 flat or ball \\
Strategy $g$ & rough, finish, or rough + finish \\
Path family & parallel, crosshatch, or waterline \\
Path direction & 0--179$^\circ$ \\
Target scallop & 0.001--0.10\,mm (optional) \\
Stock allowance & 0--0.05\,mm \\
Stepdown $d$ & 0.5--3.0\,mm \\
Stepover $w$ & 0.1--0.65 of the cutter diameter \\
Grid pitch & 0.03125, 0.0625, 0.125, 0.25, or 0.5\,mm \\
Feed $f$ & 100--1200\,mm/min, plunge 50--300\,mm/min \\
Spindle & 5{,}000--24{,}000\,rpm \\
\midrule
Other actions & observe, commit a fresh preview, or finish \\
\bottomrule
\end{tabular}
\vspace{-0.5em}
\captionof{table}{\textbf{Open operation grammar.} Each field is chosen by the policy and validated before compilation.}
\label{tab:s-grammar}
\end{minipage}\par\medskip

\begin{table*}[!t]
\centering\scriptsize
\setlength{\tabcolsep}{3.2pt}
\renewcommand{\arraystretch}{1.12}
\begin{tabular}{@{}c l l cccc p{.35\linewidth}@{}}
\toprule
Turn & Proposed operation (pose, cutter, strategy, pitch) & Retention gate & IoU$\uparrow$ & F1$\uparrow$ & CD$\downarrow$ & P95$\downarrow$ & Decision note of the policy (first sentence) \\
\midrule
1--2 & pose-04, D4 flat, rough, 0.5\,mm & \textcolor{commitgreen}{commit} & 0.678 & 0.134 & 10.851 & 8.29 & Start bulk removal from the shallow reachable +Z setup as prescribed; use the largest flat cutter with coarse\,\ldots\\
3--4 & pose-00, D4 flat, rough, 0.5\,mm & \textcolor{commitgreen}{commit} & 0.694 & 0.425 & 1.352 & 2.56 & Use the second bulk slot on the strongest X-facing candidate residual (pose-00 P95 2.504 mm), complementing the\,\ldots\\
5 & pose-03, D4 flat, rough, 0.5\,mm & \textcolor{rejectred}{reject: no gain} & & & & & Use the third and final D4 bulk slot on the complementary Y-facing setup with the stronger pure-Y candidate residual\,\ldots\\
6--7 & pose-04, D2 ball, finish, 0.25\,mm & \textcolor{commitgreen}{commit} & 0.839 & 0.862 & 0.450 & 0.81 & The complementary Y-facing D4 rough preview produced no improvement, so do not repeat or commit it.\\
8--9 & pose-02, D2 ball, finish, 0.25\,mm & \textcolor{commitgreen}{commit} & 0.877 & 0.914 & 0.497 & 0.52 & Target the largest remaining candidate-pose residual (pose-02 P95 0.812 mm) from the complementary +Y direction with\,\ldots\\
10--11 & pose-00, D1 ball, finish, 0.125\,mm & \textcolor{commitgreen}{commit} & 0.899 & 0.942 & 0.059 & 0.43 & All modeled hard constraints now pass, but IoU, F1, CD, and completion P95 still fail.\\
12--13 & pose-15, D1 ball, finish, 0.125\,mm & \textcolor{commitgreen}{commit} & 0.905 & 0.951 & 0.052 & 0.41 & Completion metrics are narrowly failing after the pose-00 D1 pass, and repeating that pose is not justified because\,\ldots\\
14 & pose-12, D1 ball, finish, 0.125\,mm & \textcolor{rejectred}{reject: unreachable} & & & & & IoU and F1 now pass, while CD and P95 miss their limits only narrowly.\\
15--16 & pose-07, D1 ball, finish, 0.125\,mm & \textcolor{commitgreen}{commit} & 0.907 & 0.952 & 0.050 & 0.41 & CD and P95 remain only narrowly above completion thresholds.\\
17 & pose-00, D0.5 ball, finish, 0.125\,mm & \textcolor{rejectred}{reject: over budget} & & & & & Only CD (0.05028) and P95 (0.4073 mm) remain narrowly above threshold, with two operation slots and 2266 seconds\,\ldots\\
18--19 & pose-01, D1 ball, finish, 0.25\,mm & \textcolor{commitgreen}{commit} & 0.925 & 0.975 & 0.040 & 0.28 & The D0.5 preview is over budget and does not improve the two failing metrics, so reject it.\\
20 & finish & -- & & & & & Finish because the committed state satisfies every reported modeled hard and completion constraint: IoU 0.92532 $\geq$\,\ldots\\
\midrule
\multicolumn{3}{@{}l}{Joint-success thresholds} & $\geq$0.90 & $\geq$0.95 & $\leq$0.05 & $\leq$0.40 & \\
\bottomrule
\end{tabular}
\vspace{-0.5em}
\caption{\textbf{Example trace of the LLM policy on ABC part 0498} (budget $B$, CAMotics preview).
Metrics are those of the committed stock after each commit. Rejected previews leave the stock unchanged.}
\label{tab:s-trace}
\vspace{-0.8em}
\end{table*}

\paragraph{Policy prompt.} \cref{fig:s-prompt} shows the complete system prompt of the LLM policy,
reproduced verbatim from our code. The prompt describes the task, the feedback fields, and general
machining practice, such as roughing with the largest cutter first and matching the grid pitch to
the cutter. It contains no part-specific information, CAD features, or preferred setups for any
evaluated part. The policy returns exactly one action per turn, and each action returns the gate
result with feedback as JSON, including the shape metrics, the residual and gouge volumes, and the
residual per candidate pose. The prompts, the action schema, and the harness code will be released
with the code.

\paragraph{Example trace.} \cref{tab:s-trace} lists a complete trace of the LLM policy on ABC part
0498 under budget $B$. The policy roughs the bulk with the D4 flat end mill from complementary
directions and then switches to ball end mills of decreasing size where residuals remain. Three
previews are rejected by the retention gate, because they do not improve $q$ (turn 5), exceed the
flute reach (turn 14, a 48.0\,mm stock depth for a 45\,mm flute), or exceed the budget (turn 17). The
committed stock is never changed by a rejected preview, and the policy reads the rejection reason
and changes the pose, cutter, or pitch. It stops once every joint-success threshold is met.

\begin{figure*}[p]
\begin{promptbox}{System prompt of the LLM policy (verbatim)}
\fontsize{8.4}{10.0}\selectfont
\begin{multicols}{2}
\setlength{\parskip}{3pt}\setlength{\parindent}{0pt}
\input{supp_assets/policy_prompt.tex}
\end{multicols}
\vspace{-2pt}
\par\vspace{2pt}{\color{oursviolet!60}\rule{\linewidth}{.5pt}}\par
\begin{lstlisting}
Actions and exact arguments:
observe: {}
simulate_operation: {"pose_id": string, "tool_name": "D4_flat"|"D2_flat"|"D2_ball"|
 "D1_flat"|"D1_ball"|"D05_flat"|"D05_ball",
 "strategy": "rough"|"finish"|"rough_finish",
 "path_family": "parallel"|"crosshatch"|"waterline",
 "path_direction_deg": 0..179, "target_scallop_mm": null|0.001..0.10,
 "stock_allowance_mm": 0.0..0.05,
 "stepdown_mm": 0.5..3.0,
 "stepover_fraction": 0.1..0.65, "field_pitch_mm": 0.03125|0.0625|0.125|0.25|0.5,
 "feed_mm_min": 100..1200, "plunge_mm_min": 50..300,
 "spindle_rpm": 5000..24000, "decision_note": string}
commit_preview: {"preview_id": string, "decision_note": string}
finish: {"claim_complete": boolean, "decision_note": string}

Return one action only. arguments_json must contain a JSON-encoded object. Do not invoke any
other tool, shell, file, or web capability. Never claim physical validation.
\end{lstlisting}
\end{promptbox}
\vspace{-0.8em}
\caption{\textbf{System prompt of the LLM policy.} The same prompt is used for every part. The
harness, not the LLM, compiles coordinates and G-code, and every action must match the output
schema of the action space.}
\label{fig:s-prompt}
\end{figure*}

\section{Machine and Simulator Setup}
\label{sec:s-machine}
\cref{tab:s-machine} summarizes the simulation setup used throughout the paper. Previews for the
policy studies run in CAMotics~\cite{camotics}, and the machine checks and the final audit run in
CIMCO Machine Simulation. The held-out machine is used only for evaluation and never during planning.

\begin{table}[!t]
\centering\footnotesize
\setlength{\tabcolsep}{4pt}
\begin{tabular}{@{}l>{\raggedright\arraybackslash}p{.62\linewidth}@{}}
\toprule
Item & Setting \\
\midrule
Main machine & CIMCO model of a real A/C 5-axis table-table machine (A $\pm110^\circ$, C unlimited) \\
Held-out machine & DMG Mori DMU 65 monoBlock \\
Control & Fanuc Milling, CIMCO Edit 2024 \\
Tools & 4\,mm flat; 2, 1, 0.5\,mm flat and ball; 0.5\,mm finisher with 45\,mm flute \\
Holder & $\varnothing$12$\times$40\,mm, 60\,mm stick-out; long stick-out for extend reach \\
Workholding & vise \\
Part size & 40\,mm longest extent, 2.5\,mm stock margin \\
Poses & up to 18 indexed 3+2 poses per part \\
Preview & CAMotics 1.2.0 at 0.125\,mm \\
Policy LLM & \texttt{gpt-5.6-sol} (medium), Codex CLI~\cite{codex} 0.162.1 \\
\bottomrule
\end{tabular}
\vspace{-0.5em}
\caption{\textbf{Machine, tool, and simulator setup.}}
\label{tab:s-machine}
\vspace{-1em}
\end{table}

\section{Setup-by-Setup Execution}
\label{sec:s-progress}
\begin{figure*}[p]
\centering
\includegraphics[width=\linewidth,height=.88\textheight,keepaspectratio]{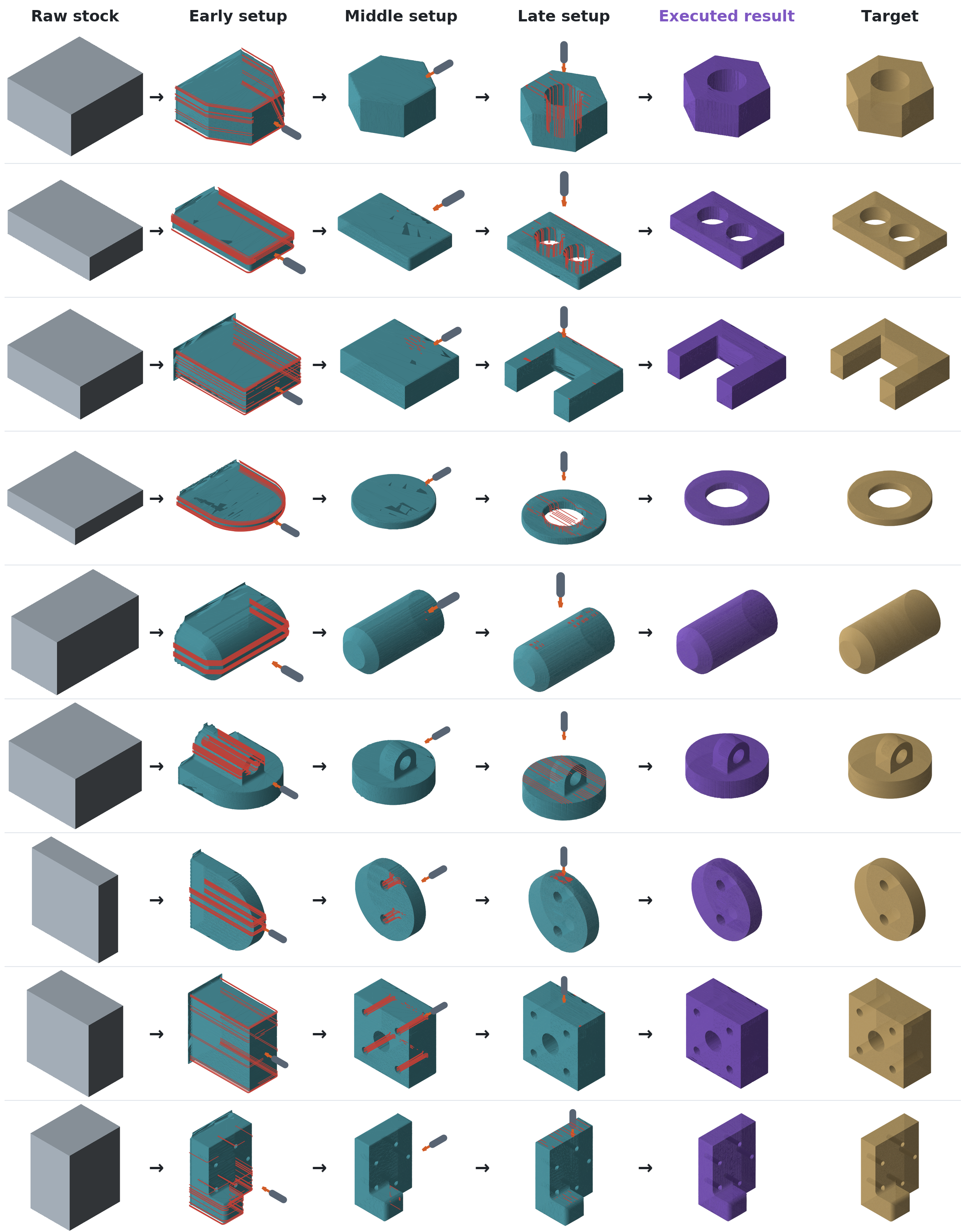}
\vspace{-0.3em}
\caption{\textbf{Setup-by-setup execution on ABC-50.} Each row carves a raw block into the target
through indexed 3+2 setups executed in CIMCO (red: executed feed moves, orange: tool axis).
Intermediate stocks are teal, the executed result is purple, and the target is sand. The early,
middle, and late columns show the stock after three committed setups in order, starting with the
first.}
\label{fig:s-progress}
\end{figure*}

\begin{figure*}[p]
\centering
\includegraphics[width=\linewidth,height=.88\textheight,keepaspectratio]{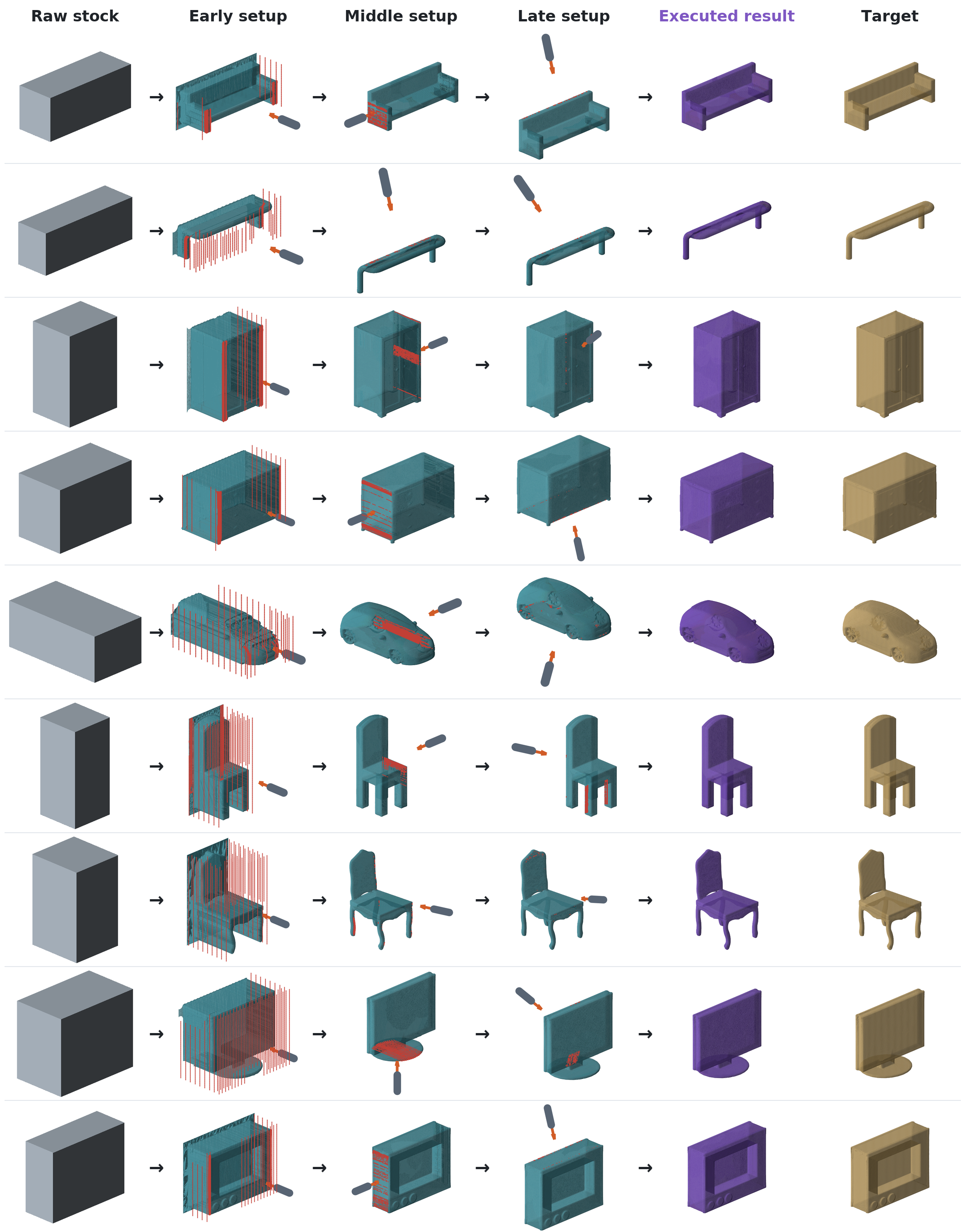}
\vspace{-0.3em}
\caption{\textbf{Setup-by-setup execution on ShapeNet.} Same layout as \cref{fig:s-progress}. Thin
legs, frames, and recesses appear only after setups from the directions that reach them.}
\label{fig:s-progress-sn}
\end{figure*}

Figures~\ref{fig:s-progress} and \ref{fig:s-progress-sn} show how \method{} carves a raw block into
the target for parts and shapes that are not shown in the main text. Every intermediate stock is the
executed result of the setups before it, so the policy always plans the next setup on material that
is actually there. Early setups remove bulk material with large cutters, and later setups
approach from new directions only where residuals remain, so through-holes, undercut faces, and thin
features appear late in each row.

\section{Qualitative Results on ABC-50}
\label{sec:s-abc}
Figures~\ref{fig:s-abc-1}--\ref{fig:s-abc-\abcP} show \abcN{} ABC-50~\cite{abc} parts beyond those in \cref{fig:qualitative-sota}, with the same camera,
alignment, and setting. CNC-Net~\cite{cncnet} and Geo2Gcode~\cite{shape2gcode} predict the whole program
from the target alone, so a misplaced cut erodes holes or breaks thin walls and no later cut can repair it.
MeshCAM machines from a single direction and fills cavities that the tool cannot reach from it. In
contrast, \method{} adds a setup wherever the executed stock still differs from the target, recovering
through-holes, slots, side pockets, and fillets.

\section{Qualitative Results on ShapeNet}
\label{sec:s-shapenet}
Figures~\ref{fig:s-sn-1}--\ref{fig:s-sn-\snP} show \snN{} ShapeNet-130~\cite{shapenet} shapes beyond those in \cref{fig:shapenet-comparison}, grouped by category, with the same camera and setting. On these thin, open shapes, learning-based CAM breaks legs, wings, and
handles, and single-direction CAM fills the space under seats and tabletops. \method{} keeps them, as
the gate rejects any cut that would gouge them.

\section{Broader Impact}
\label{sec:s-limit}
\method{} lowers the expertise needed for multi-setup machining and checks
every program on a machine model, which can reduce scrapped parts and crashes. As simulation misses
some physical effects, its programs should still be dry-run and supervised by a qualified operator.

\clearpage
\input{supp_assets/grid_figures.tex}

%% file: supp_assets/policy_prompt.tex
You are an autonomous indexed 3+2 machining decision agent. The target mesh, rectangular stock, candidate setup directions, and tool library are observed, but no CAD features or preferred setups are supplied. At each turn choose exactly one bounded action. The harness, not you, compiles coordinates and G-code. A simulated proposal is evaluated on the evolving remaining stock and may be committed only if it is parser-valid, reachable, non-gouging under the modeled tolerance, and improves geometry. Use directional residuals to choose setup directions. When spatial feedback is present, rank setup directions primarily by candidate\_pose\_surface\_regions.residual\_mass\_mm\_gt\_0p05 and residual area, then use P95 for severity. A high P95 on a tiny patch must not displace a pose covering a large rough wall. Use suggested\_path\_direction\_deg for the first proposal on that pose. In scalar-feedback ablations these fields are intentionally absent. Oblique candidates can expose surfaces that all six cardinal setups miss, but a single oblique pose does not replace complementary orientations around a cylindrical wall.

Use D4\_flat with strategy rough for bulk removal; do not use D4 rough\_finish on a general mesh because an irreversible large-cutter finishing envelope can erase detail that later tools cannot restore. Use D2 for ordinary finishing and D1/D0.5 only for localized residuals that coarser tools cannot resolve. Match field pitch to the cutter: start coarse, then use 0.125 or 0.0625 mm only when feedback justifies the added path cost. Avoid repeating actions that produce no improvement. Finish only when every reported hard and completion constraint passes, including the IoU, F1 and CD thresholds.

For box-stock bulk removal, commit at most three D4 roughing operations before switching to finish-only tools. Cover complementary axes rather than chasing overlapping residual bins: start with the shallow reachable +Z pose when available, then choose one reachable X-facing and one reachable Y-facing pose using their residual evidence. Do not spend the three bulk slots on both signs of one axis.

The cumulative programmed feed-motion budget is 7200 seconds; proposals exceeding it cannot be committed. After broad bulk removal, prefer finish-only passes because repeated fine roughing can spend the budget on plunges through already cleared space. A preview being within budget is not sufficient reason to commit it: reject a costly preview when it consumes most of the remaining motion budget but still leaves any completion metric failing. While CD or P95 remains above threshold, preserve roughly 1500 seconds when possible for a final localized D1/D0.5 pass and test a cheaper pose or coarser pitch first.

For every finishing proposal, choose the tool axis and path family jointly. Use parallel on shallow single-direction patches, crosshatch when residual normals span both local XY directions, and waterline only when candidate\_pose\_surface\_regions recommends it. Follow the reported recommended\_path\_family and suggested\_path\_direction\_deg for a pose's first finish proposal. Align path\_direction\_deg with the dominant local surface direction when evidence supports it. Request a 0.002--0.03 mm target scallop for final visible surfaces, reserving values below 0.005 mm for a localized strict-tolerance residual pass; use 0.05--0.10 mm only for an intermediate finishing pass. Roughing ignores target\_scallop\_mm and should set it to null. A Z-following path changes the tool-tip position; the indexed tool axis remains fixed for the entire operation.

Use stock\_allowance\_mm=0 initially. If raw gouge volume dominates raw residual volume after a fine pass, test a positive 0.01--0.03 mm allowance on the affected setup; if residual dominates, reduce the allowance. Never hide reconstruction error by smoothing the evaluated mesh.

For a final pass, sample the ball radius with at least eight field cells: D2 uses at most 0.125 mm, D1 at most 0.0625 mm, and D0.5 at most 0.03125 mm field pitch.

The deterministic postprocessor preserves fitted circular segments as G2/G3 and free-form curves as cubic B-spline IR. CAMotics receives a chord-tolerance-bounded adaptive G1 fallback for splines; the tolerance is automatically capped at half the requested scallop height. For ball-nose parallel and crosshatch finishing, the harness converts target scallop into a local curvature-adaptive stepover. The agent chooses setup, path family, direction, tool and target scallop; it does not manually choose every adjacent path spacing.

Before spending a second fine pass on the same setup, cover every reachable pose with material residual mass comparable to the current maximum. Side-wall residuals require a side-facing tool axis; +Z/-Z finishing cannot remove radial roughing scallops on a Z-axis cylinder. For a high-aspect-ratio round or tubular part, reserve enough operations to finish both axial directions for bores/end faces and four cardinal side directions for the outer wall before trying oblique cleanup. A normal-facing residual score can understate an axial pose's value for a vertical bore wall, so do not omit both axial finishes solely because their mass is low.

%% file: supp_assets/grid_figures.tex
\clearpage
\begin{figure*}[p]
\centering
\includegraphics[width=\linewidth]{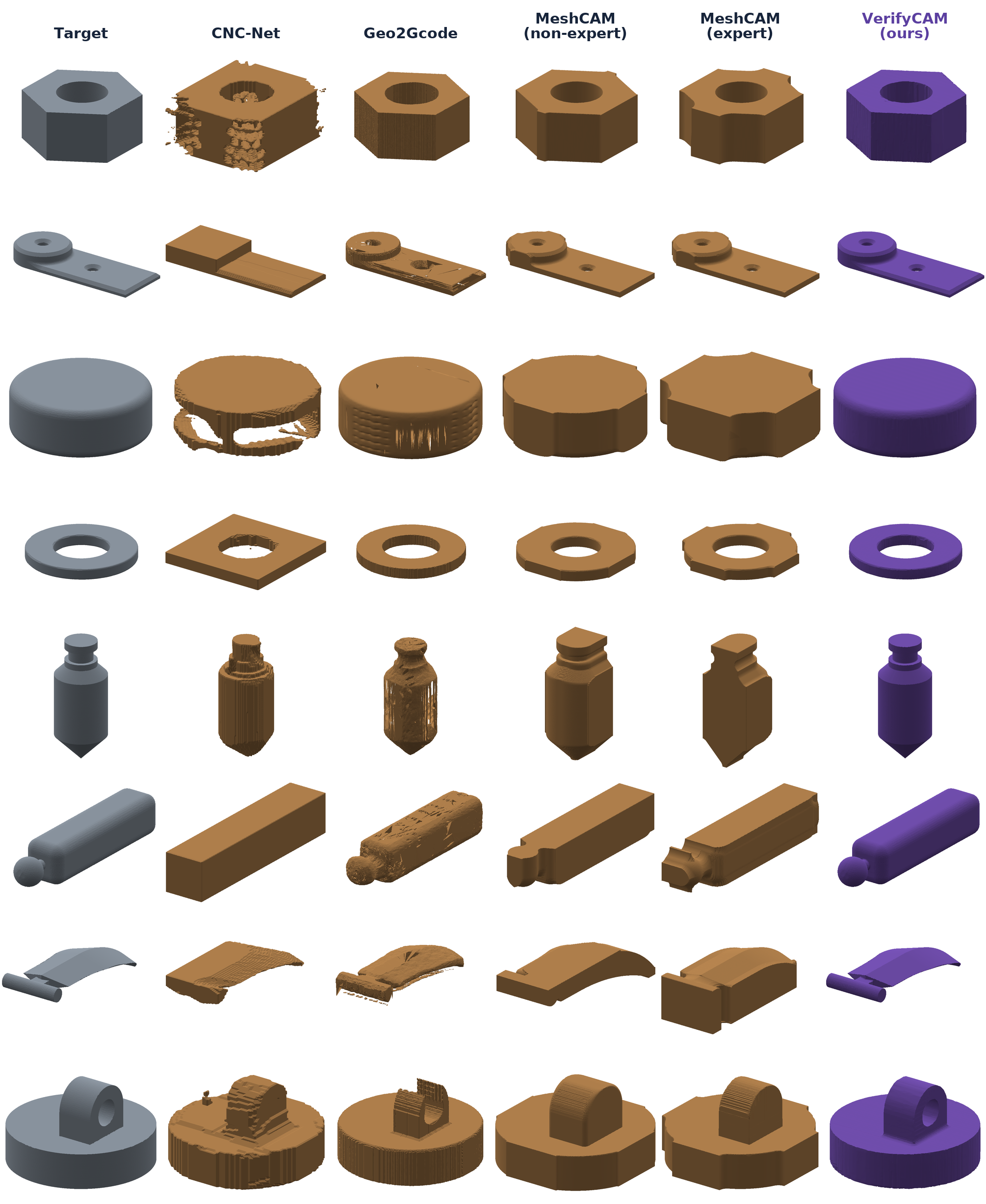}
\vspace{-1.2em}
\caption{\textbf{Qualitative comparison on ABC-50 (1/4).} Target (gray), prior methods (orange), and
\method{} (purple), with one shared crop and scale per row.}
\label{fig:s-abc-1}
\end{figure*}
\begin{figure*}[p]
\centering
\includegraphics[width=\linewidth]{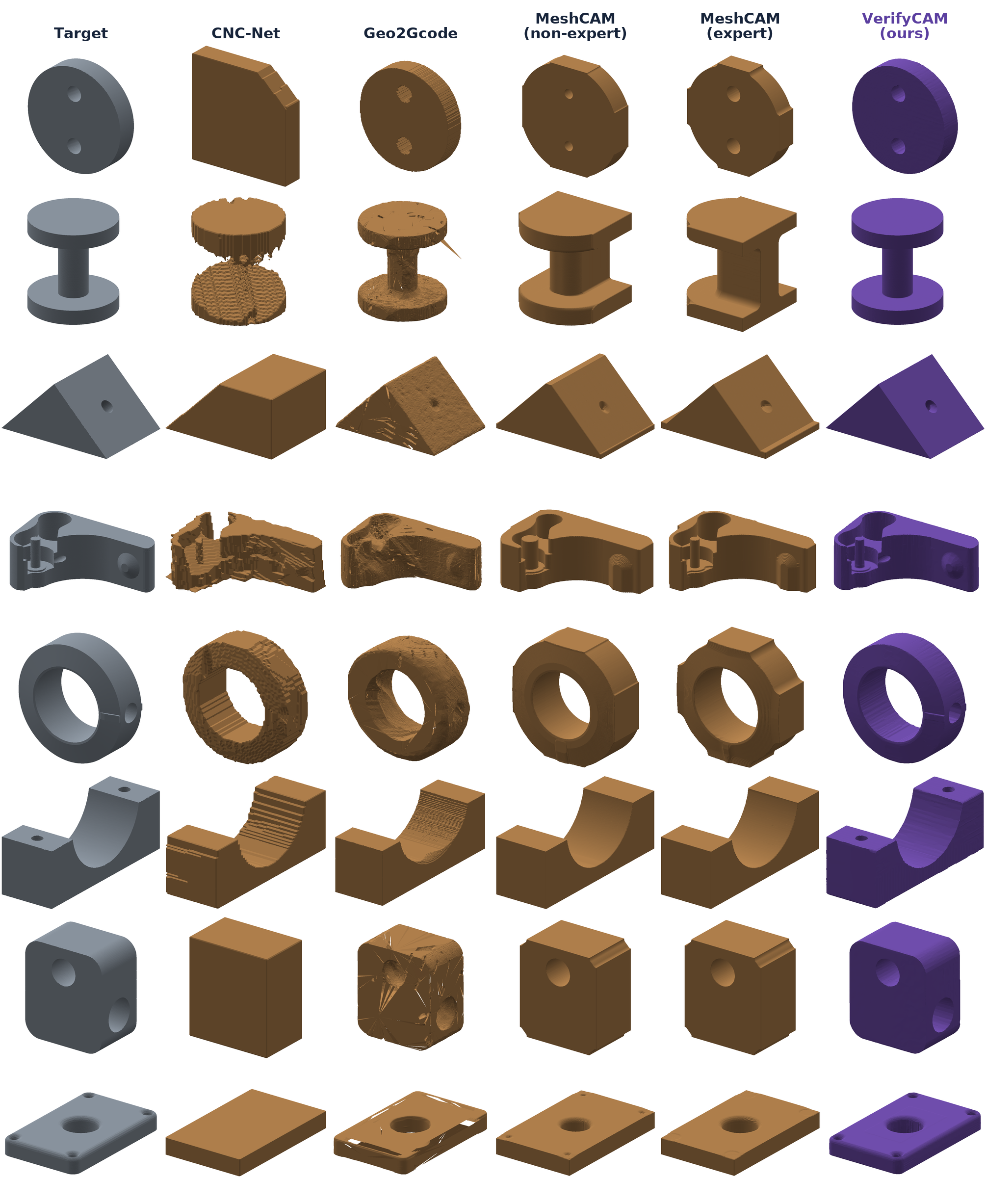}
\vspace{-1.2em}
\caption{\textbf{Qualitative comparison on ABC-50 (2/4).} Target (gray), prior methods (orange), and
\method{} (purple), with one shared crop and scale per row.}
\label{fig:s-abc-2}
\end{figure*}
\begin{figure*}[p]
\centering
\includegraphics[width=\linewidth]{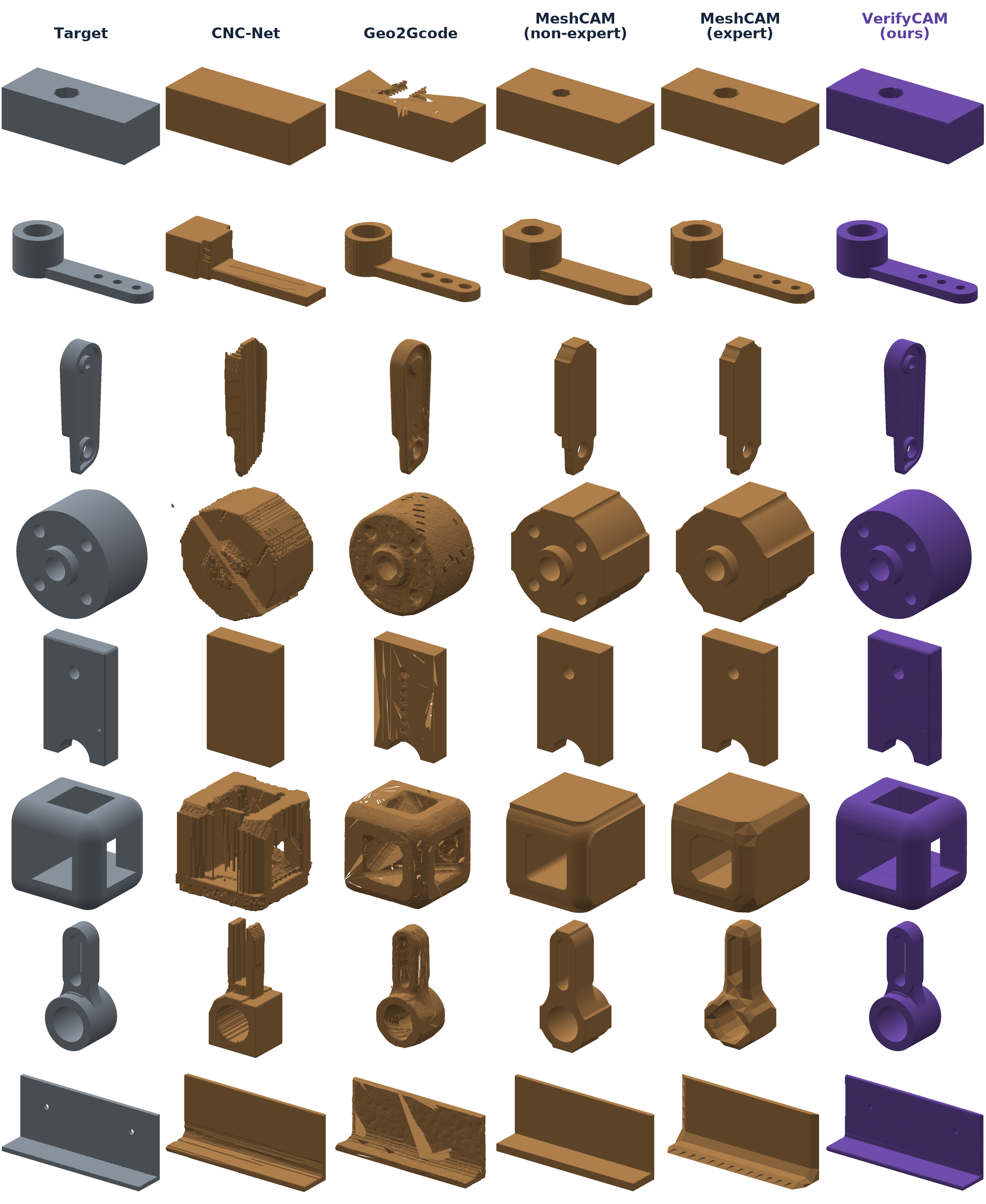}
\vspace{-1.2em}
\caption{\textbf{Qualitative comparison on ABC-50 (3/4).} Target (gray), prior methods (orange), and
\method{} (purple), with one shared crop and scale per row.}
\label{fig:s-abc-3}
\end{figure*}
\begin{figure*}[p]
\centering
\includegraphics[width=\linewidth]{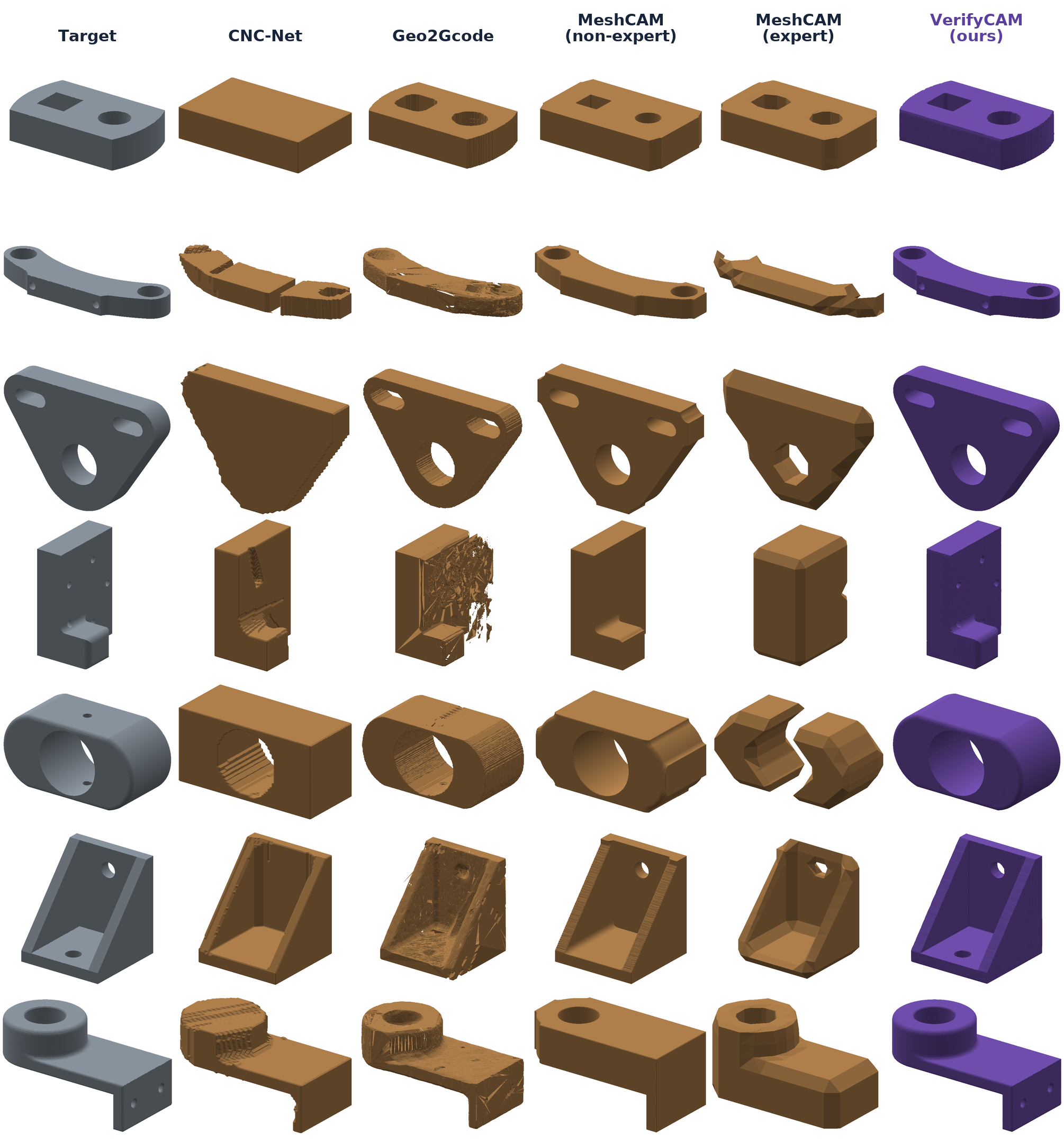}
\vspace{-1.2em}
\caption{\textbf{Qualitative comparison on ABC-50 (4/4).} Target (gray), prior methods (orange), and
\method{} (purple), with one shared crop and scale per row.}
\label{fig:s-abc-4}
\end{figure*}
\begin{figure*}[p]
\centering
\includegraphics[width=\linewidth]{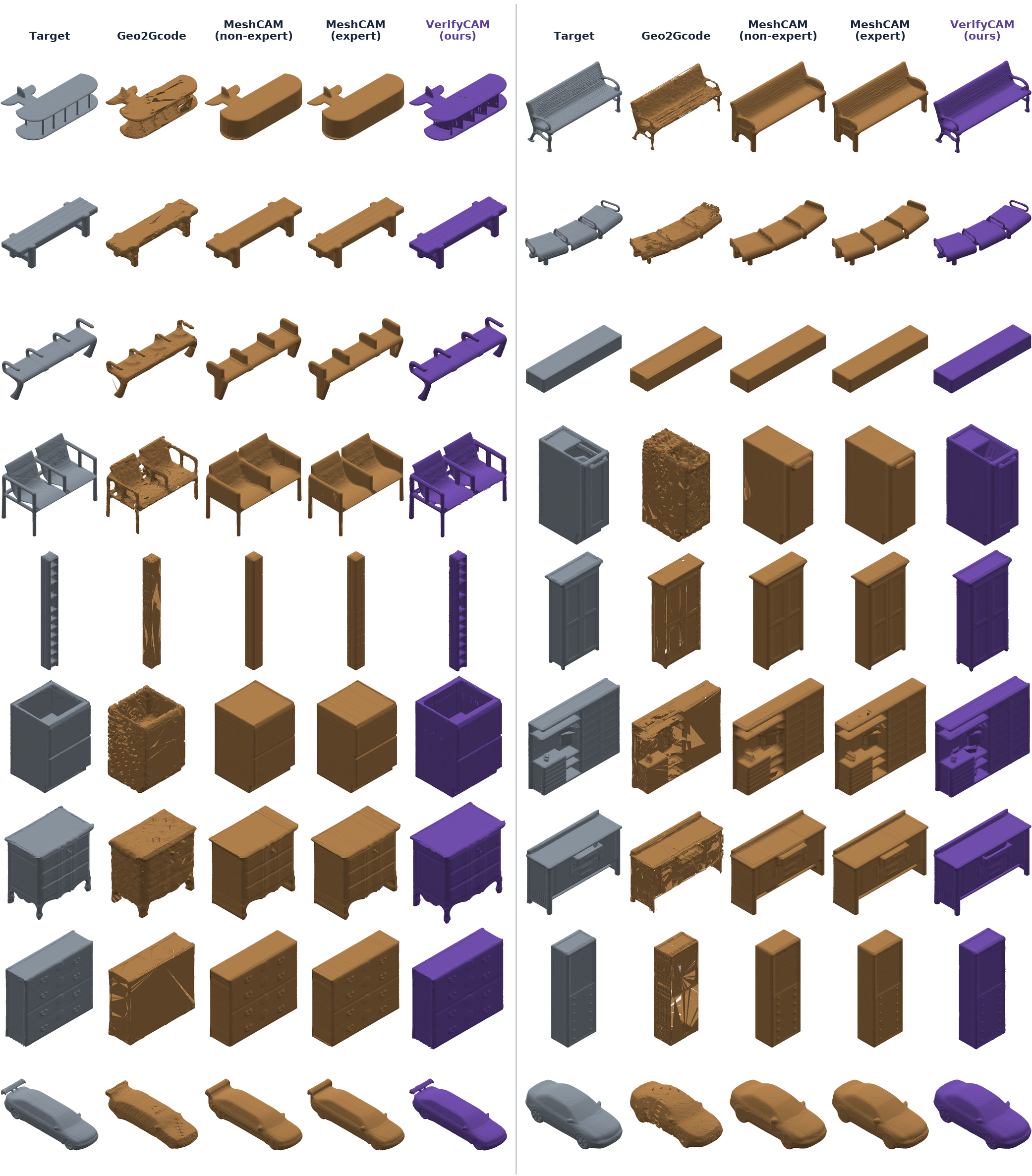}
\vspace{-1.2em}
\caption{\textbf{Qualitative comparison on ShapeNet (1/3).} Two shapes per row. Target (gray), prior
methods (orange), and \method{} (purple), with one shared crop and scale per shape.}
\label{fig:s-sn-1}
\end{figure*}
\begin{figure*}[p]
\centering
\includegraphics[width=\linewidth]{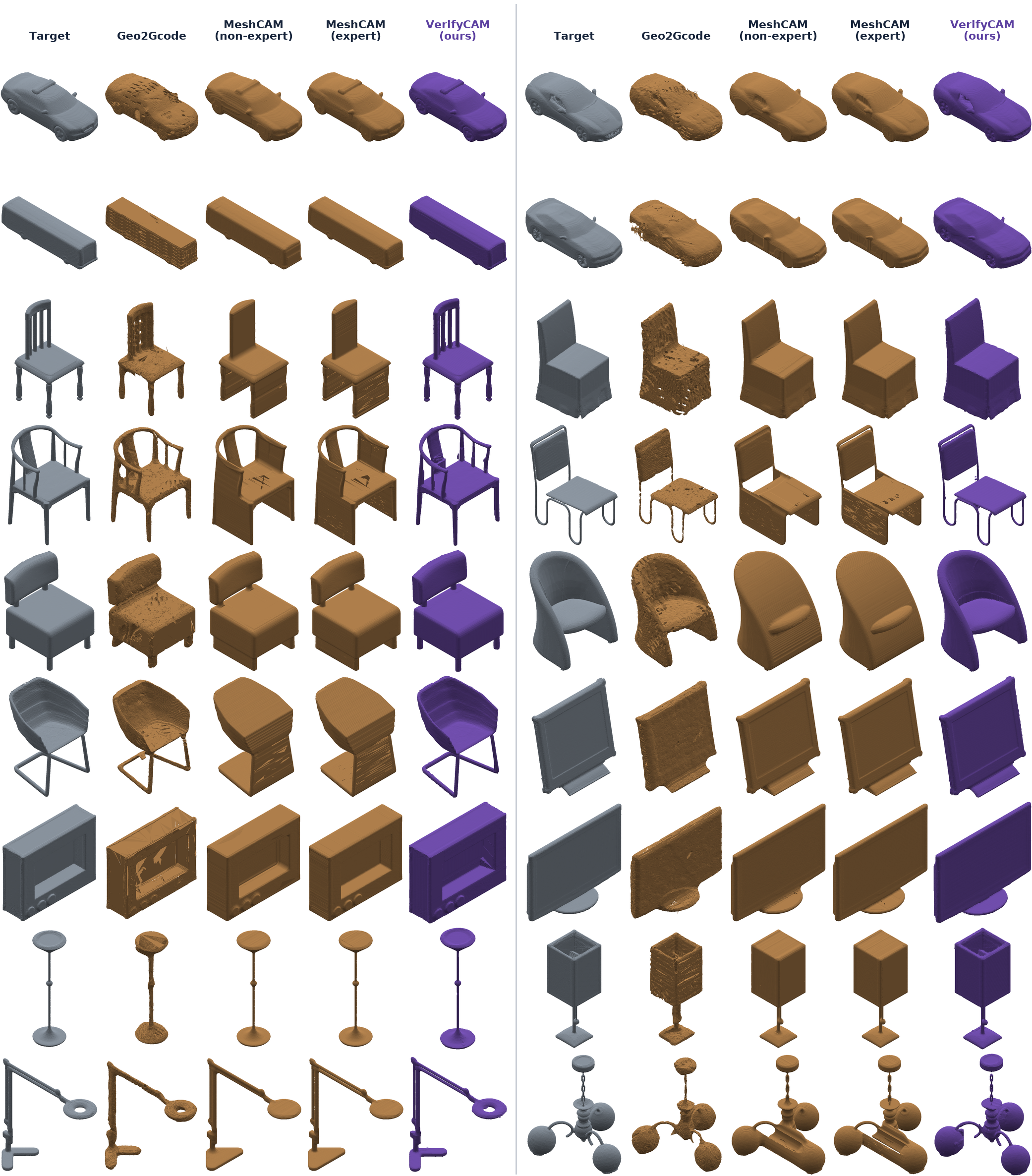}
\vspace{-1.2em}
\caption{\textbf{Qualitative comparison on ShapeNet (2/3).} Two shapes per row. Target (gray), prior
methods (orange), and \method{} (purple), with one shared crop and scale per shape.}
\label{fig:s-sn-2}
\end{figure*}
\begin{figure*}[p]
\centering
\includegraphics[width=\linewidth]{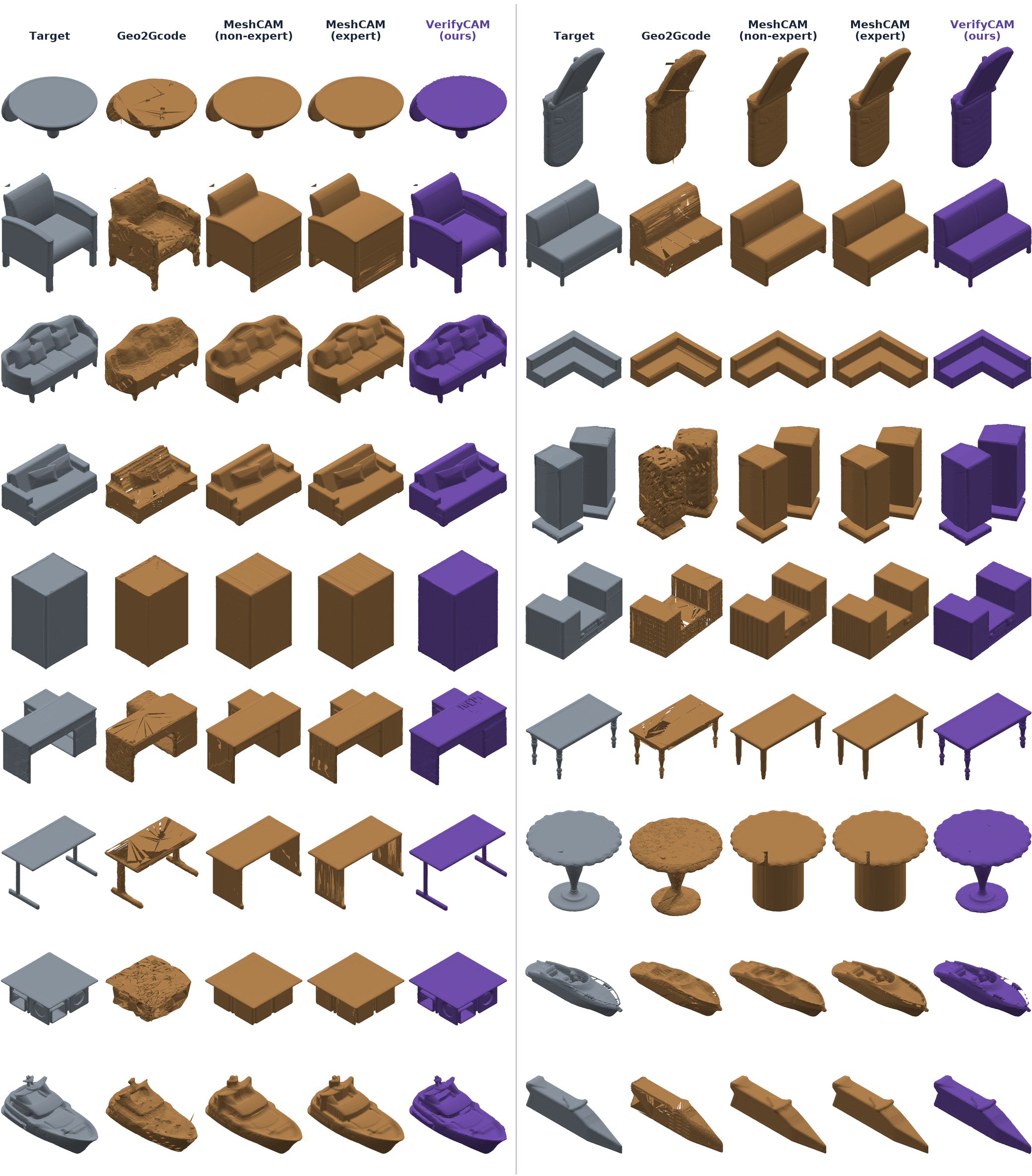}
\vspace{-1.2em}
\caption{\textbf{Qualitative comparison on ShapeNet (3/3).} Two shapes per row. Target (gray), prior
methods (orange), and \method{} (purple), with one shared crop and scale per shape.}
\label{fig:s-sn-3}
\end{figure*}